%% file: main.tex
\documentclass[10pt,twocolumn,letterpaper]{article}

\usepackage[pagenumbers]{cvpr} 

\input{preamble}

\definecolor{cvprblue}{rgb}{0.21,0.49,0.74}
\usepackage[pagebackref,breaklinks,colorlinks,allcolors=cvprblue]{hyperref}

\def\confName{CVPR}
\def\confYear{2027}

\title{Natural Image and Video Foundation Models Become Strong and Scalable 3D Medical Segmenters}

\author{
Yuwen Chen\thanks{Work done while at
Siemens Healthineers.}\\
Siemens Healthineers\\
Duke University
\and
Guillaume Chabin\\
Siemens Healthineers
\and
Sasa Grbic\\
Siemens Healthineers
\and
Han Liu\\
Siemens Healthineers
}

\begin{document}

\makeatletter
\g@addto@macro\@maketitle{%
    \vspace{8pt}%
    \includegraphics[width=\linewidth]{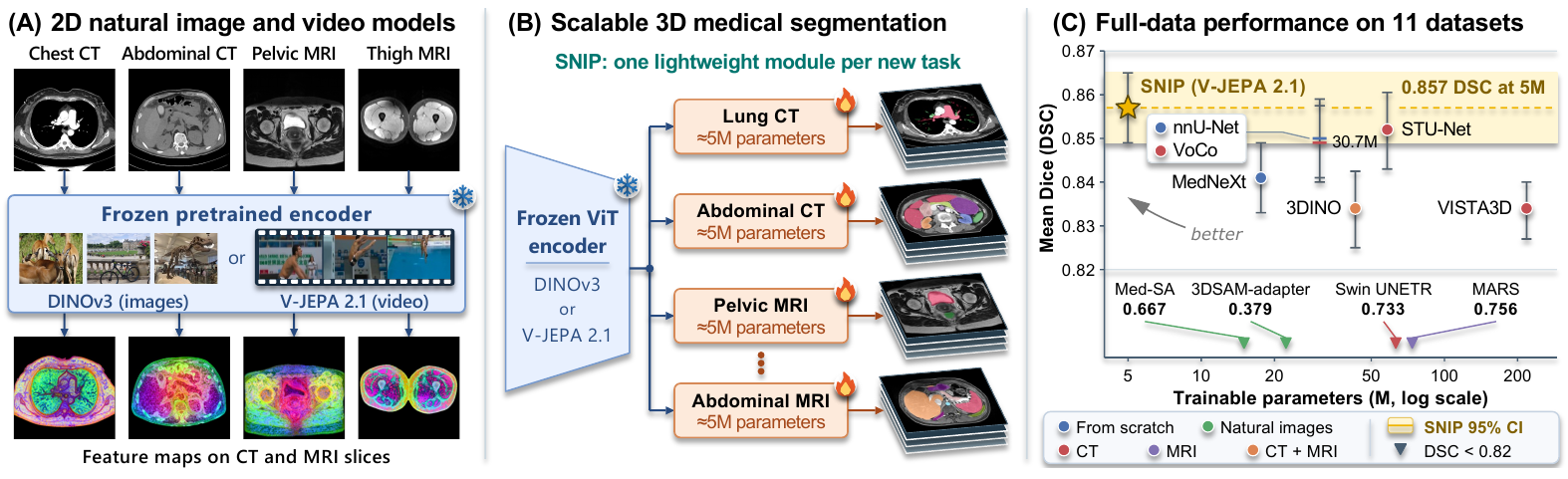}%
    \par\vspace{3pt}%
    \refstepcounter{figure}\label{fig:teaser}%
    \noindent\begin{minipage}{\linewidth}%
        \footnotesize\textbf{Figure~\thefigure.}~\textbf{From 2D vision foundation models to scalable and strong 3D medical segmenters.}
        \textbf{(A)}~Off-the-shelf image and video foundation models pretrained on natural images and videos, such as DINOv3 and V-JEPA, provide semantically rich and generalizable visual representations.
        \textbf{(B)}~SNIP keeps the pretrained backbone frozen and adapts it to diverse 3D medical segmentation tasks using only a lightweight adaptation module with around 5M trainable parameters.
        \textbf{(C)}~With only 5M trainable parameters, SNIP achieves the best overall segmentation performance among other 3D baselines, including models trained from scratch, general-purpose foundation models, and medical CT/MRI foundation models.
    \end{minipage}%
    \vspace{6pt}%
}
\makeatother

\maketitle
\input{sec/0_abstract}
\input{sec/1_intro}
\input{sec/2_related}
\input{sec/3_method}
\input{sec/4_experiments}
\input{sec/6_conclusion}

\section*{Acknowledgments}
We thank the Touchstone team for independently evaluating SNIP on the Touchstone benchmark and for their support with the evaluation process.

{
    \small
    \bibliographystyle{ieeenat_fullname}
    \bibliography{main}
}

\clearpage
\appendix
\section*{Supplementary Material}
\input{sec/X_suppl}

\end{document}

%% file: preamble.tex
\usepackage[table]{xcolor}

\usepackage{iftex}
\ifPDFTeX
\else
	\usepackage{fontspec}
\fi
\usepackage{booktabs}
\usepackage{enumitem}
\usepackage{makecell}
\usepackage{amsmath}
\usepackage{amssymb}
\usepackage{graphicx}
\usepackage{pifont}
\usepackage{float}
\usepackage{algorithm}
\usepackage{algpseudocode}
\newcommand{\cmark}{\textcolor{catNatural}{\ding{51}}}
\newcommand{\xmark}{\textcolor{black!30}{\ding{55}}}

\newcommand{\ci}[2]{#1\textsubscript{\kern0.1em\textcolor{black!45}{$\pm$#2}}}

\definecolor{catScratch}{HTML}{4C72B0}
\definecolor{catNatural}{HTML}{55A868}
\definecolor{catMedCT}{HTML}{C44E52}
\definecolor{catMedMRI}{HTML}{8172B3}
\definecolor{catMedBoth}{HTML}{DD8452} 
\newcommand{\catdot}[1]{\textcolor{#1}{\raisebox{0.15ex}{\scalebox{0.7}{$\bullet$}}}}

\definecolor{dsHead}{HTML}{45C4C4}   
\definecolor{dsHeadTxt}{HTML}{E8722C}
\definecolor{dsSection}{HTML}{D8F1F1}
\definecolor{dsAlt}{HTML}{F3F5F5}    
\newcommand{\dotScratch}{\catdot{catScratch}\,}
\newcommand{\dotNatural}{\catdot{catNatural}\,}
\newcommand{\dotMedCT}{\catdot{catMedCT}\,}
\newcommand{\dotMedMRI}{\catdot{catMedMRI}\,}
\newcommand{\dotMedBoth}{\catdot{catMedBoth}\,}



%% file: sec/0_abstract.tex
\begin{abstract}
Volumetric medical image segmentation is commonly believed to benefit from large-scale 3D medical pretraining. However, such pretraining requires substantial medical data and computational resources, while its necessity remains insufficiently studied, especially as foundation models pretrained on natural images and videos already provide rich and generalizable representations. Meanwhile, existing state-of-the-art methods often require task-specific end-to-end finetuning of large pretrained models, limiting their scalability across diverse medical applications. To address these limitations, we introduce \textbf{SNIP}, a lightweight and \textbf{S}calable framework that directly adapts frozen \textbf{N}atural \textbf{I}mage and video \textbf{P}retrained foundation models to 3D medical segmentation. Across diverse CT, MRI, and CBCT datasets, SNIP achieves performance comparable to or better than strong 3D medical-pretrained baselines, across multiple data regimes. SNIP also ranks \textbf{first} on the Touchstone benchmark, achieving an average DSC of 91.5\%. Our results highlight the strong potential of natural image and video pretrained encoders for effective volumetric medical image segmentation, providing a scalable and competitive alternative to large-scale medical pretraining across diverse medical imaging tasks.
\end{abstract}

%% file: sec/1_intro.tex
\section{Introduction}
\label{sec:intro}

Volumetric medical image segmentation plays an important role in a wide range of clinical workflows, from body composition analysis~\cite{gu2025segmentanybone,dong2026segment,melba:2025:026:chen,chen2027legsegnet} to treatment planning~\cite{erdur2025deep,xu2024advances}. Over the past decade, the field has largely relied on 3D convolutional networks trained from scratch for individual segmentation tasks, with nnUNet~\cite{isensee2021nnunet} serving as the standard baseline. More recently, substantial effort has shifted toward 3D medical foundation models pretrained on large collections of CT and MRI volumes~\cite{vista3d,voco,stunet,3dino,mars}, driven by the success of pretraining in natural image vision. However, this paradigm requires substantial data curation and computational resources, partly driven by concerns that domain gaps may limit the transferability of natural image foundation models to medical segmentation.

Medical foundation models for segmentation are typically developed through three main pretraining paradigms: supervised pretraining on large-scale annotated medical datasets~\cite{stunet,swinunetr,vista3d}, self-supervised pretraining from scratch on medical data~\cite{voco}, and continued self-supervised pretraining of natural image foundation models on medical images~\cite{3dino,meddinov3,mars}. Despite their methodological differences, all three paradigms rely on substantial amounts of domain-specific medical data, which can be challenging to collect and curate at scale. Interestingly, a recent study~\cite{anymc3d} demonstrates that features learned from natural images (e.g., DINOv3~\cite{dinov3}) can be effectively adapted to 3D medical classification, achieving superior performance compared to medically pretrained encoders. This finding raises a question: can natural image and video foundation models achieve similarly competitive performance in 3D medical segmentation, extending from image-level tasks (i.e., classification) to pixel-level tasks (i.e., segmentation)?

Most publicly available visual foundation models, including DINOv3~\cite{dinov3} and V-JEPA~\cite{vjepa2}, are pretrained on natural images or videos and learn rich, transferable representations, as shown in ~\cref{fig:teaser}(A). However, their potential for volumetric medical image segmentation remains underexplored due to substantial architectural and domain differences. Effectively transferring these representations requires both capturing volumetric spatial context and preserving the generalizable knowledge learned during pretraining. This leads to two key questions: (i) Can natural pretrained representations be efficiently leveraged for volumetric medical segmentation? (ii) How do these models compare with medical pretrained models for 3D medical image segmentation?

Existing approaches to adapting foundation models for 3D medical segmentation have several key limitations. First, many rely on task-specific end-to-end finetuning of large pretrained models, introducing substantial computational and parameter costs when scaling across diverse applications~\cite{stunet,voco,vista3d,3dino,swinunetr,mars}. Second, existing adaptation strategies are often not specifically designed for volumetric segmentation, with limited 3D modeling that may prevent full exploitation of the rich representations learned by pretrained foundation models~\cite{sam3d,xie2024sam}. Third, several studies focus primarily on few-shot or zero-shot settings, where segmentation performance often remains substantially below fully supervised performance and may fall short of clinically acceptable accuracy~\cite{silva2025towards,xie2024sam}. Finally, evaluations are frequently restricted to specific datasets, imaging modalities, or anatomical targets, making it difficult to assess generalization across diverse 3D medical segmentation tasks~\cite{chen2025sam2med3d,silva2025towards,xie2024sam,li2024promise}.

To address these limitations, we systematically investigate how natural image and video foundation models can be effectively adapted to 3D volumetric medical segmentation without domain-specific pretraining or end-to-end finetuning. We introduce \textbf{SNIP}, a scalable solution combining frozen pretrained backbones with efficient spatiotemporal adaptation and a compact 3D decoder. We further establish a diverse evaluation testbed spanning multiple data regimes (from limited to full supervision), imaging modalities, and anatomical targets to reflect a broad range of practical clinical scenarios. Our contributions are summarized as follows:

\begin{enumerate}
    \item \textbf{Systematic analysis of current medical foundation model paradigms.} We identify key limitations in existing 3D medical segmentation pipelines, including limited scalability, suboptimal volumetric adaptation, narrow data regimes, and restricted evaluation scope.
    \item \textbf{A scalable adaptation framework for 3D medical segmentation.} We propose \textbf{SNIP}, which adapts natural image and video foundation models to volumetric segmentation using frozen backbones and lightweight trainable modules, achieving competitive performance with only approximately 5M trainable parameters per task. 
    \item \textbf{Comprehensive evaluation across diverse clinical settings.} We benchmark SNIP across multiple imaging modalities, anatomical targets, and data regimes, enabling a systematic comparison with strong 3D medical-pretrained baselines. SNIP also ranks first on the \href{https://github.com/MrGiovanni/Touchstone}{Touchstone benchmark}.
    \item \textbf{Insights into pretraining and adaptation for volumetric segmentation.} Our results demonstrate that natural image and video foundation models can achieve competitive performance against 3D medical-pretrained baselines without domain-specific pretraining, highlighting a scalable alternative for diverse volumetric medical segmentation tasks.
\end{enumerate}

%% file: sec/2_related.tex
\section{Related Work}
\label{sec:related}

\begin{figure*}[!h]
    \centering
    \includegraphics[width=\linewidth]{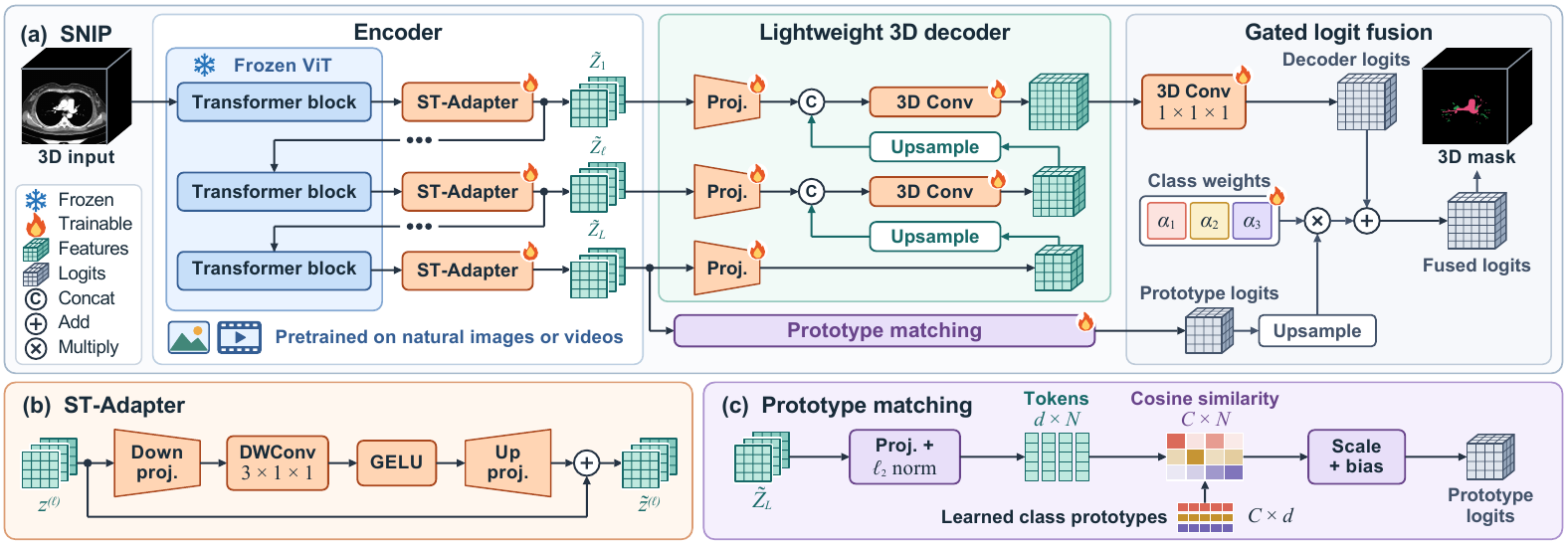}
    \caption{\textbf{Overview of SNIP.} Frozen image and video foundation backbones are adapted to 3D medical segmentation using lightweight 3D adapters, a multi-scale decoder, and a prototype-guided branch. Only adaptation modules are trained.}
    \label{fig:pipeline}
\end{figure*}

\subsection{Automatic 3D Medical Image Segmentation}
Automatic 3D medical image segmentation has been extensively studied using volumetric convolutional neural networks (CNNs) and transformer architectures. nnU-Net~\cite{isensee2021nnunet} remains a strong reference baseline, while methods such as MedNeXt~\cite{mednext}, and Primus~\cite{wald2025primus} explore different backbone designs to further improve segmentation performance. More recently, medical foundation models have leveraged large-scale supervised or self-supervised pretraining on medical volumes~\cite{stunet,voco,vista3d}, as well as continued pretraining of natural image foundation models on unlabeled medical data~\cite{3dino,meddinov3,mars}. Our work instead explores how far general-purpose image and video foundation models can be directly adapted to 3D medical segmentation without additional medical pretraining.

\subsection{2D Image and Video Foundation Models}
Self-supervised image foundation models, including DINOv3~\cite{dinov3}, as well as masked autoencoders~\cite{mae}, learn rich and transferable visual representations from large-scale natural images. Video foundation models such as V-JEPA~\cite{vjepa2} further capture spatiotemporal structure through latent-space prediction. These models have demonstrated strong representation capabilities across diverse visual tasks. The strong general-purpose representations (~\cref{fig:teaser}(A)) learned by these models motivate us to explore a more effective and scalable adaptation for 3D medical image segmentation.

\subsection{3D Medical Foundation Models}
Large-scale pretraining on 3D medical volumes has recently become a popular paradigm for developing medical foundation models. These approaches include supervised pretraining on annotated data, such as STUNet~\cite{stunet} and VISTA3D~\cite{vista3d}, and self-supervised methods such as VoCo~\cite{voco} and 3DINO~\cite{3dino}. While these models learn strong volumetric representations, they typically require substantial amounts of labeled or unlabeled medical data. In addition, medical imaging varies substantially across modalities and acquisition sequences. Models pretrained on a specific medical modality may not generalize well to others~\cite{jiang2025benchmarking}, limiting their scalability across different medical tasks. This motivates us to explore natural image and video foundation models, which are agnostic to specific medical modalities and may provide a more scalable backbone for 3D medical segmentation.

\subsection{Adapting 2D Models to 3D Segmentation}
Recent studies have explored adapting 2D image and video foundation models to volumetric medical segmentation. Many of these efforts focus on adapting SAM to 3D, either by fine-tuning lightweight modules while keeping the image encoder largely frozen or by introducing explicit volumetric modeling through 3D adapters and cross-slice interaction~\cite{3dsamadapter,medsa}. Other methods process 3D volumes with frozen 2D encoders followed by lightweight 3D decoders~\cite{sam3d}. Related work has also explored video foundation models by treating volumetric slices as sequential frames~\cite{chen2025accelerating}. These studies demonstrate the feasibility of transferring pretrained 2D and video representations to 3D medical segmentation. However, most studies are limited to specific datasets or task settings, making it unclear how well these approaches generalize across different modalities, anatomies, and data regimes~\cite{chen2025sam2med3d,silva2025towards,xie2024sam,li2024promise}.

%% file: sec/3_method.tex
\section{Methods}
\label{sec:methods}

Given the rich and generalizable representations of 2D image and video foundation models, we aim to adapt frozen backbones for voxel-level prediction using few trainable parameters. We introduce \emph{SNIP} (\cref{fig:pipeline}), which incorporates three lightweight components: adapters within pretrained blocks, a prototype branch to regularize the feature space, and a compact decoder to fuse features and generate voxel-level predictions. We describe each component below.

\subsection{Problem Setting}
\label{sec:problem}
Formally, given an input volume $\mathbf{x}\in\mathbb{R}^{1\times D\times H\times W}$, the model predicts voxel-level logits $\mathbf{y}\in\mathbb{R}^{C\times D\times H\times W}$ over $C$ target classes. The backbone $f_{\theta}$ remains frozen throughout training, while only the adapters $A_{\phi}$, decoder $D_{\psi}$, and prototype branch $P_{\omega}$ are optimized.

\subsection{Feature Extractors}
\label{sec:backbones}
We focus on popular 2D image and video pretrained backbones, including
DINOv3~\cite{dinov3} and V-JEPA 2.1~\cite{vjepa2}. Each backbone is used as a
frozen feature extractor. For DINOv3, embeddings are extracted from each
slice independently and then stacked to form a 3D feature volume:
\begin{equation}
\mathbf{Z}_{\mathrm{DINO}}
=\operatorname{Concat}_{d}
\left[f_\theta(\mathbf{x}_{1}), f_\theta(\mathbf{x}_{2}), \ldots,
f_\theta(\mathbf{x}_{D})\right]
\end{equation}
where $\mathbf{x}_{d}$ denotes the $d$-th slice. For V-JEPA, the depth
axis is treated as time, and embeddings are extracted from the whole
input volume in one pass:
\begin{equation}
\mathbf{Z}_{\mathrm{V\mbox{-}JEPA}}=f_\theta(\mathbf{x})
\end{equation}
Therefore, the extracted feature volumes have sizes
$\mathbf{Z}_{\mathrm{DINO}}\in\mathbb{R}^{B\times C_e\times D\times H/p\times W/p}$
and
$\mathbf{Z}_{\mathrm{V\mbox{-}JEPA}}\in\mathbb{R}^{B\times C_e\times D/t\times H/p\times W/p}$
where $B$ is the batch size, $C_e$ is the backbone embedding dimension, $p$ is the patch size, and
$t$ is the temporal tubelet stride.

\subsection{Feature Adaptation}
\label{sec:adapt}
To adapt the frozen foundation features to volumetric medical segmentation,
we insert lightweight ST-Adapters~\cite{stadapter} into the pretrained
backbone. At the $l$-th block, the adapter introduces a trainable residual
branch:
\begin{equation}
\tilde{\mathbf{z}}^{(l)}
=
\mathbf{z}^{(l)}
+
A_{\phi_l}\!\left(\mathbf{z}^{(l)}\right)
\end{equation}
where $\mathbf{z}^{(l)}$ is the intermediate token features and
$\phi_l$ contains the trainable parameters of the adapter. After reshaping
the tokens into their volumetric feature grid, the adapter is implemented as
a lightweight space--time bottleneck:
\begin{equation}
\small
A_{\phi_l}\!\left(\mathbf{z}^{(l)}\right)
=
\mathbf{W}^{(l)}_{\mathrm{up}}
\,\sigma\!\left(
\operatorname{DWConv}_{3\times1\times1}
\left(
\mathbf{W}^{(l)}_{\mathrm{down}}\mathbf{z}^{(l)}
\right)
\right)
\end{equation}
where $\mathbf{W}^{(l)}_{\mathrm{down}}$ and
$\mathbf{W}^{(l)}_{\mathrm{up}}$ project the features to and from a
low-dimensional bottleneck, and
$\operatorname{DWConv}_{3\times1\times1}$ performs local feature mixing
along the depth dimension.

For DINOv3, the adapter introduces inter-slice interaction into features that are otherwise extracted independently from each slice. For V-JEPA, although the backbone already captures spatiotemporal context, the ST-Adapter further refines local interactions along the depth dimension, providing an explicit bias toward the spatial continuity of volumetric medical structures. In both cases, the pretrained backbone remains frozen, and only the adapter parameters are optimized during training.

\subsection{A Lightweight Multi-scale CNN Decoder}
\label{sec:decoder}
Given the feature representations provided by the frozen backbone, we use a lightweight 3D CNN decoder $D_\psi$ to fuse multi-scale features and recover voxel-level predictions. For either $\mathbf{Z}_{\mathrm{DINO}}$ or $\mathbf{Z}_{\mathrm{V\mbox{-}JEPA}}$, let $\mathbf{Z}_l$, $l=1,\ldots,L$, denote the feature maps extracted from different backbone stages. At each decoder stage, a lightweight projection $\mathbf{P}_l(\cdot)$ first maps the corresponding backbone feature to the decoder width, followed by upsampling and feature fusion:
\begin{equation}
\mathbf{H}_{l}
=
\operatorname{Conv}\!\left(
\operatorname{Upsample}(\mathbf{H}_{l+1})
\Vert
\mathbf{P}_l(\mathbf{Z}_l)
\right)
\end{equation}
where $\Vert$ denotes concatenation and $\mathbf{H}_{L+1}$ is initialized from the deepest backbone feature. We follow the 3D convolutional decoder design of nnUNet~\cite{isensee2021nnunet} with reduced channel width for better scalability. Deep supervision is applied to the intermediate decoder outputs during training.

\subsection{Prototype Branch}
\label{sec:proto}
Prior work shows that general-purpose foundation model features can capture semantic structure without task-specific training~\cite{dino,dinov3,cuttano2026insid3}. For example, self-supervised vision transformer features can localize foreground regions, while nearest-feature matching with few labeled examples can produce reasonable dense predictions. This motivates us to examine whether  adapted features retain class-wise prototype structure that directly supports segmentation.

\begin{figure}[t]
\centering
\includegraphics[width=\linewidth]{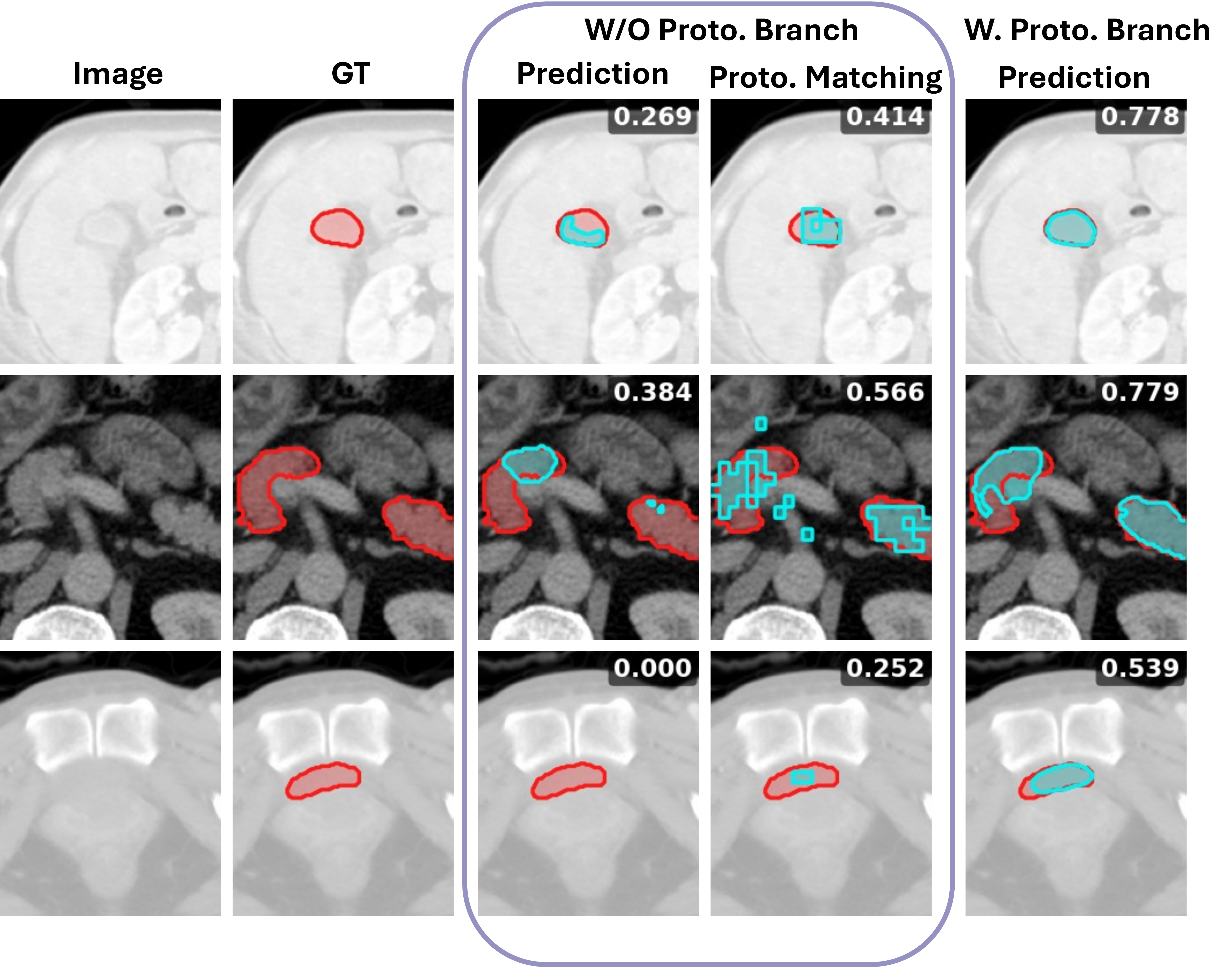}
\caption{\textbf{Effect of the prototype branch.} Left to right: input image, ground truth, predictions without prototype branch, prototype matching map, and predictions with prototype branch. Prototype matching uses adapted tokens and class prototypes averaged over training set, with the map upsampled to image resolution.}
\label{fig:proto}
\end{figure}

To examine this, we use a SNIP model trained on AMOS-CT~\cite{amos} in the 5-shot setting without the prototype branch. Let $\mathbf{Z}_L$ denote its deepest adapted feature map, $\mathbf{z}_i\in\mathbb{R}^{C_e}$ an individual token, and $y_i$ its corresponding downsampled ground truth label. For each class $c$, we compute a fixed prototype by averaging the corresponding token features from the training set $\mathcal{S}$:
\begin{equation}
\boldsymbol{\mu}_c
=
\frac{\bar{\mathbf{m}}_c}{\|\bar{\mathbf{m}}_c\|_2},
\qquad
\bar{\mathbf{m}}_c
=
\frac{1}{|\mathcal{I}_c|}
\sum_{i\in\mathcal{I}_c}
\frac{\mathbf{z}_i}{\|\mathbf{z}_i\|_2}
\end{equation}
where
$\mathcal{I}_c=\{\,i \mid y_i=c,\ \mathbf{z}_i\in\mathcal{S}\,\}$
contains all training tokens belonging to class $c$. Each test token is then assigned to the class with the highest cosine similarity:
\begin{equation}
\hat{y}_i
=
\arg\max_c
\frac{\mathbf{z}_i^\top\boldsymbol{\mu}_c}
{\|\mathbf{z}_i\|_2}
\end{equation}
The resulting prototype logits are upsampled from the coarse token grid to the input resolution to obtain a dense prediction map. As shown in Fig.~\ref{fig:proto}, the decoder may produce incorrect predictions (\emph{W/O Proto.\ Branch}), while prototype matching can still localize the target structure (\emph{Proto.\ Matching}). This indicates that the adapted token space contains useful class-discriminative information that is not fully utilized by the decoder. 

Motivated by this observation, we introduce a prototype branch that replaces fixed class-wise mean prototypes with learnable prototypes optimized jointly with the segmentation model. The resulting prototype logits are then gated into the decoder output to provide complementary class-aware guidance for the final predictions (\emph{W.\ Proto.\ Branch}).

Specifically, let $\mathbf{z}_i$ and $y_i$ denote an adapted token and its corresponding downsampled label. We first project each token into a $d$ dimensional prototype space using a learnable linear projection $g_\omega$, followed by $\ell_2$ normalization:
\begin{equation}
\mathbf{u}_i =
\frac{g_\omega(\mathbf{z}_i)}{\|g_\omega(\mathbf{z}_i)\|_2},
\qquad
\mathbf{q}_c =
\frac{\mathbf{p}_c}{\|\mathbf{p}_c\|_2}
\end{equation}
where $\mathbf{p}_c$ denotes the learnable prototype for class $c$, and $\mathbf{q}_c$ is its normalized representation. We compute the prototype similarity logits using cosine similarity with temperature $\tau$:
\begin{equation}
\small
s_{ic}
=
\frac{\mathbf{u}_i^\top \mathbf{q}_c}{\tau},
\quad
\mathcal{L}_{\mathrm{ce}}^{\mathrm{proto}}
=
-\frac{1}{M}
\sum_{i=1}^{M}
\log
\frac{\exp(s_{i y_i})}
{\sum_{c\in\mathcal{C}_B}\exp(s_{ic})}
\end{equation}
where $\mathcal{C}_B$ denotes the classes present in the current batch. To further separate prototypes from different classes, we introduce a prototype repulsion loss:
\begin{equation}
\mathcal{L}_{\mathrm{rep}}
=
\frac{1}{|\mathcal{C}_B|(|\mathcal{C}_B|-1)}
\sum_{c\neq c'}
\operatorname{ReLU}
\left(
\mathbf{q}_c^\top\mathbf{q}_{c'}
\right)
\end{equation}

Beyond regularizing the adapted feature space, the prototype branch directly contributes to the final segmentation. For each token $i$ and class $c$, the prototype branch produces:
\begin{equation}
P_{\mathrm{proto}}(i,c)
=
\rho\,\mathbf{u}_i^\top\mathbf{q}_c+b_c
\end{equation}
where $\rho$ and $b_c$ are learnable scaling and bias terms. The resulting prototype logits $P_{\mathrm{proto}}$ are reshaped to the coarse token grid, upsampled to the corresponding decoder resolution, and fused with the decoder logits through a learnable per class gate $\boldsymbol{\alpha}$:
\begin{equation}
P_{\mathrm{fused}}^{(s)}
=
P_{\mathrm{dec}}^{(s)}
+
\boldsymbol{\alpha}
\odot
\operatorname{Resize}_s
\left(
P_{\mathrm{proto}}
\right)
\end{equation}
The prototype objective is defined as:
\begin{equation}
\mathcal{L}_{\mathrm{proto}}
=
\lambda_{\mathrm{proto}}(t)
\left(
\mathcal{L}_{\mathrm{ce}}^{\mathrm{proto}}
+
\beta\mathcal{L}_{\mathrm{rep}}
\right)
\end{equation}
which encourages the adapted tokens to form more distinct class-wise prototypes. The schedule of $\lambda_{\mathrm{proto}}(t)$ is provided in the appendix \ref{sec:suppl-details}.

\subsection{Optimization objective}
\label{sec:training}
The segmentation objective $\mathcal{L}_{\mathrm{seg}}$ combines Dice and cross entropy losses across all deep supervision scales with geometrically decaying weights, following nnU-Net. Since the prototype branch also contributes directly to the final prediction, we further supervise the ungated prototype logits $P_{\mathrm{proto}}$ with a Dice and cross entropy loss $\mathcal{L}_{\mathrm{proto}}^{\mathrm{seg}}$ at the token grid. This directly encourages $P_{\mathrm{proto}}$ to produce a meaningful segmentation before fusion with the decoder output. The final training objective is
\begin{equation}
\mathcal{L}
=
\mathcal{L}_{\mathrm{seg}}
+
\mathcal{L}_{\mathrm{proto}}
+
\gamma\,\mathcal{L}_{\mathrm{proto}}^{\mathrm{seg}}
\end{equation}
where $\mathcal{L}_{\mathrm{proto}}$ denotes the prototype separability objective and $\gamma$ controls the contribution of the prototype segmentation loss. Additional training details are provided in Sec.~\ref{sec:exp}.

%% file: sec/4_experiments.tex
\input{tables/datasets}

\section{Experiments}
\label{sec:exp}
We evaluate whether natural image and video foundation models can be efficiently adapted for 3D medical segmentation. We compare SNIP with competitive 2D models, 3D models, medical pretrained foundation models, and existing natural image adaptation methods across diverse modalities, anatomies, and data regimes (full data, 20-shot, and 5-shot).

\subsection{Experiment Setup}
\paragraph{Implementation details.}
While SNIP supports various foundation model backbones, we primarily focus on frozen ViT-B checkpoints for our experiments. DINOv3 processes the volume slice by slice, while V-JEPA treats the depth dimension as time. We follow the default nnUNet pipeline for image normalization, resampling, patch size, batch size, and data augmentation. For each downstream segmentation task, SNIP trains only lightweight components on top of the frozen backbone, enabling efficient and scalable adaption. Training uses AdamW with separate learning rates for the decoder and adapter, together with warmup and polynomial decay. Within each data regime, all foundation model variants follow the same training pipeline. All training experiments are run on a single NVIDIA H100 GPU. We report Dice similarity coefficient (DSC) and normalized surface Dice (NSD). Further details are provided in the Appendix \ref{sec:suppl-details}.

\paragraph{Datasets.}
We develop and evaluate SNIP across 15 public and private datasets covering CT, CBCT, and MRI, and spanning the head and neck, lung, abdomen, pelvis, and knee. Each task is evaluated across multiple data regimes, from 5-shot to full data. Table~\ref{tab:datasets} summarizes the datasets and evaluation settings. We use AMOS-CT and MRISegmentator primarily for architecture exploration and method development, and exclude them from the main benchmark.

\paragraph{Competing baselines.}
We compare four main groups of methods. \textbf{SNIP} refers to our framework with different foundation backbones, including DINOv3~\cite{dinov3}, V JEPA 2.1~\cite{vjepa2}, and MedDINOv3~\cite{meddinov3}. \textbf{Natural image foundation models} include Med-SA~\cite{medsa}, 3DSAM-Adapter~\cite{3dsamadapter}, and SegDINO~\cite{segdino}, which adapt 2D on natural image pretrained foundation models to medical segmentation. \textbf{Medical foundation models} include STUNet~\cite{stunet}, VoCo~\cite{voco}, VISTA3D~\cite{vista3d}, Swin UNETR~\cite{swinunetr}, and MARS~\cite{mars}, 3DINO~\cite{3dino}. We further distinguish these models based on their pretraining modalities, including CT, MRI, and CT $+$ MRI. \textbf{From scratch 3D baselines} include nnUNet~\cite{isensee2021nnunet} and MedNeXt~\cite{mednext}, which are trained without pretrained initialization. For all competing methods, we follow their standard training configurations.

\subsection{Results and Key Observations}

\begin{figure*}[t]
\centering
\includegraphics[width=\textwidth]{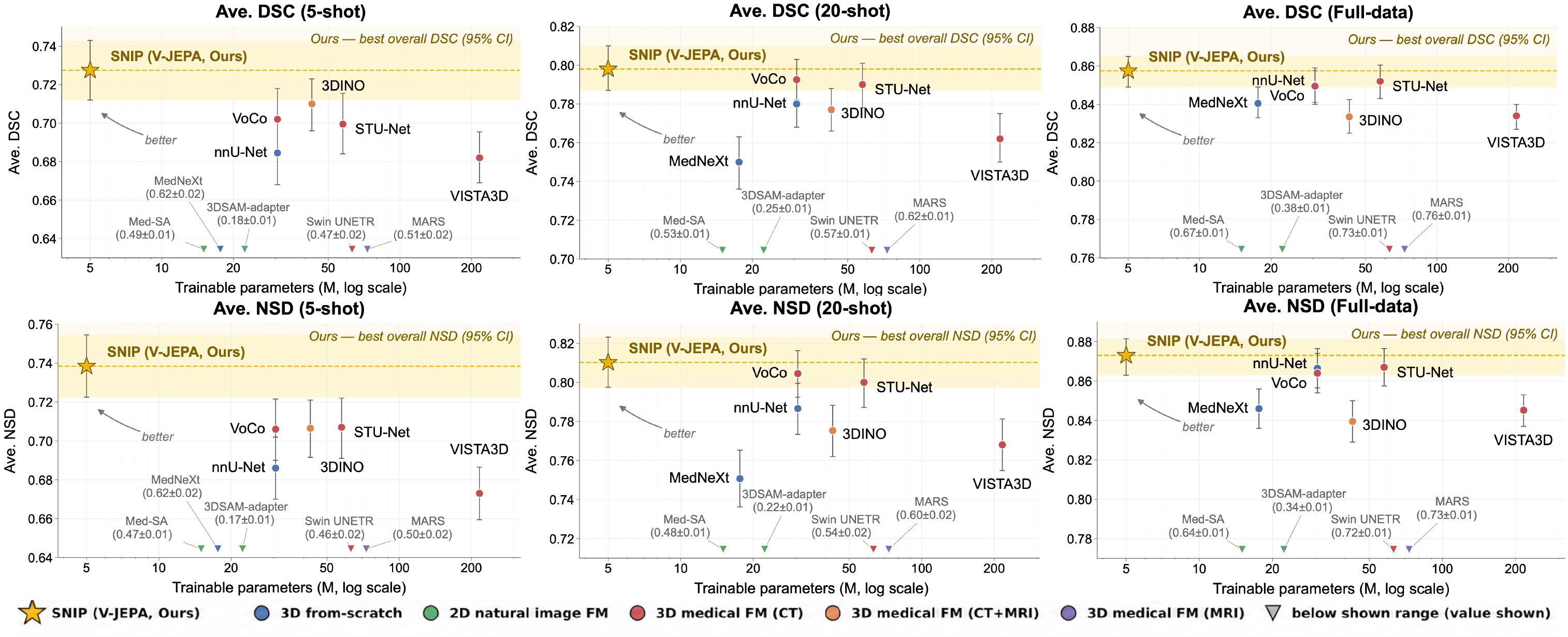}
\caption{\textbf{Performance and trainable parameters on the main benchmark.}
The figures show the average DSC (top) and NSD (bottom) across D1 to D12, excluding D7, versus the number of trainable parameters. SNIP with the V-JEPA backbone achieves the best overall performance with only 5M trainable parameters across different data regimes. Error bars indicate the 95\% confidence intervals.}
\label{fig:perf-vs-param}
\end{figure*}

\paragraph{Obs. 1: Superior performance with minimal trainable parameters and without medical pretraining.}\leavevmode\\
SNIP achieves the strongest overall performance while requiring only 5M trainable parameters, enabling efficient adaptation across diverse segmentation tasks. With V-JEPA backbone, SNIP achieves DSC scores of $0.728$, $0.798$, and $0.857$ in the 5-shot, 20-shot, and full data settings, with average ranks of $3.3$, $2.9$, and $2.8$ (Tables~\ref{tab:main-5shot}, \ref{tab:main}, and~\ref{tab:main-full}). Similarly, NSD scores reach $0.738$, $0.810$, and $0.873$ across the three data regimes (Tables~\ref{tab:main-nsd-5shot}, \ref{tab:main-nsd}, and~\ref{tab:main-nsd-full}). For DSC, the strongest baselines are 3DINO at 5-shot ($0.710$), VoCo at 20-shot ($0.792$), and STU-Net with full data ($0.852$). For NSD, the corresponding strongest baselines are STU-Net ($0.707$), VoCo ($0.804$), and STU-Net ($0.867$).

Notably, these baselines rely on medical pretraining, while V-JEPA is pretrained only on natural videos. SNIP still achieves superior overall performance with substantially fewer trainable parameters, using $6.1\times$ fewer than nnU-Net or VoCo, $8.6\times$ fewer than 3DINO, $11.6\times$ fewer than STU-Net, and $43.5\times$ fewer than VISTA3D. These results show that, with appropriate adaptation, natural video foundation models can transfer effectively to 3D medical segmentation without additional medical pretraining and with only lightweight task specific optimization.

\paragraph{Obs. 2: Lightweight adaptation generalizes across tasks.}\leavevmode\\
Across our comprehensive testbed datasets spanning diverse modalities, anatomies, and data regimes, SNIP demonstrates consistently strong performance. With V-JEPA backbone, SNIP performs strongly on both CT/CBCT and MRI, maintaining competitive average ranks from 5-shot to full-data training (Tables~\ref{tab:main-5shot} and~\ref{tab:main-full}). Furthermore, SNIP achieves the highest mean DSC on WORD across all three data regimes and matches or exceeds the brain MRI pretrained nnSSL model on MSD Hippocampus (Tables~\ref{tab:sweep-word} and~\ref{tab:sweep-brain}), while using substantially fewer trainable parameters. In addition, the adaptation also transfers efficiently to 2D natural image backbones. With DINOv3, SNIP remains competitive on both CT/CBCT and MRI. These results demonstrate the scalability of the proposed framework and its generalizability across backbone types.

\paragraph{Obs. 3: Medical pretraining may not be
necessary.}\leavevmode\\
\textbf{The benefit of medical pretraining depends on modality and data regime.}
Within the same SNIP framework, we compare DINOv3 with MedDINOv3, which continues pretraining DINOv3 on CT data, allowing a controlled assessment of additional domain-specific pretraining. On CT/CBCT, MedDINOv3 outperforms DINOv3 in low-data settings, at both 5-shot ($0.698$ vs.\ $0.669$ DSC) and 20-shot ($0.763$ vs.\ $0.738$ DSC). However, this advantage does not consistently extend across modalities. On MRI, DINOv3 surpasses MedDINOv3 by 20-shot, suggesting that continued medical pretraining is most beneficial when pretraining and downstream modalities align under limited supervision. This modality dependence may limit scalability, as new imaging domains could require additional pretraining. Furthermore, V-JEPA achieves comparable CT/CBCT performance without any medical pretraining, further suggesting that strong low-data performance does not necessarily require domain-specific pretraining (Tables~\ref{tab:main-5shot} and~\ref{tab:main}).

\textbf{With sufficient supervision, the medical prior disappears.}
We further assess the impact of medical pretraining with sufficient supervision. DINOv3 slightly surpasses MedDINOv3 on both CT/CBCT ($0.826$ vs.\ $0.818$ DSC) and MRI ($0.885$ vs.\ $0.882$ DSC), achieving higher overall DSC ($0.853$ vs.\ $0.847$) and a better average rank ($4.4$ vs.\ $6.0$). Similarly, DINOv3 outperforms MedDINOv3 in boundary accuracy across modality groups. Furthermore, V-JEPA, pretrained only on natural videos, achieves the best overall performance with $0.857$ DSC and an average rank of $2.8$, surpassing all compared CT pretrained medical foundation models. These results suggest that continued medical pretraining offers diminishing benefits with increasing task-specific supervision. This trend is also reflected qualitatively in the appendix feature visualizations (Figures~\ref{fig:vjepa-viz}--\ref{fig:vjepa-viz6}), where the adapted V-JEPA features show clear separation between foreground and background despite the backbone never being pretrained on medical data. Overall, additional large-scale medical pretraining may not be necessary when sufficient labeled data are available (Tables~\ref{tab:main-full} and~\ref{tab:main-nsd-full}).

\paragraph{Obs. 4: The adaptation strategy matters.}\leavevmode\\
The adaptation strategy significantly affects downstream segmentation performance. With identical frozen backbones and matched decoder settings, the ST-Adapter consistently outperforms LoRA across different data regimes (Table~\ref{tab:ablation-adapter}), suggesting that generic parameter-efficient adaptation may be suboptimal for volumetric segmentation. Unlike LoRA, the ST-Adapter explicitly models local depth interactions while maintaining few trainable parameters. Moreover, feature visualizations in Appendix \ref{sec:suppl-viz} (Figures~\ref{fig:vjepa-viz}--\ref{fig:vjepa-viz6}) further show clearer separation between foreground and background in the adapted features. This aligns with Obs. 3, where effectively adapted natural image and video features achieve competitive or superior performance compared with medical-pretrained models. Thus, these results highlight the importance of adaptation design.

\paragraph{Obs. 5: Compact decoder suffices for strong results}\leavevmode\\
Moreover, we find that decoder capacity has only a limited effect on segmentation performance. On AMOS-CT, varying the decoder channel width from $8$ to $320$ results in similar performance across all data regimes, with the smallest configuration using only $3.7$M trainable parameters remaining competitive with larger decoders (Table~\ref{tab:decoder-width}). This trend extends to the full benchmark, where the $8$-channel decoder closely matches the default $128$-channel decoder across tasks and data regimes in both DSC and NSD (Tables~\ref{tab:cmax-vjepa} and~\ref{tab:cmax-dino}). These results suggest that a compact decoder (0.05M) is sufficient to leverage adapted backbone features, allowing SNIP to remain lightweight and scalable without sacrificing segmentation performance.

\input{tables/benchmark}

\input{tables/ablation-adapter}

\input{tables/decoder-width}

\paragraph{1st Place on Touchstone \cite{bassi2024touchstone}.}
SNIP ranks first among the compared methods on the
\href{https://github.com/MrGiovanni/Touchstone}{Touchstone benchmark}
(Table~\ref{tab:benchmark}), achieving an average DSC of 91.5\%
and outperforming all compared methods, including those pretrained
on large-scale medical data. Notably, SNIP achieves the best performance using only natural video foundation models, without additional medical pretraining or end-to-end finetuning.

\paragraph{Ablation study.}In this section, we analyze the effectiveness of each key design in SNIP.

\textbf{Adapters.} Table~\ref{tab:ablation} shows that ST-Adapter improves segmentation across all data regimes on AMOS-CT and MRISegmenter. It also outperforms LoRA under matched decoder settings (Table~\ref{tab:ablation-adapter}), highlighting the benefit of explicit depth-wise adaptation, even for V-JEPA, which already captures temporal information.

\textbf{Multi-scale fusion.} Based on Table~\ref{tab:ablation}, multi-scale fusion yields small but consistent gains on AMOS-CT and MRISegmenter, especially with limited data, while full-data performance remains unchanged. Aggregating multi-scale features thus provides a modest, reliable refinement of effectively adapted backbone features.

\textbf{Prototype branch.} Based on Table~\ref{tab:ablation}, adding the prototype branch further improves segmentation performance, with larger gains in the 5-shot setting and smaller differences as more supervision becomes available.

\textbf{Additional analyses.} The appendix provides several additional studies of SNIP, including full per-task DSC and NSD comparisons across all data regimes (Appendix~\ref{sec:suppl-quant}), backbone scaling from V-JEPA ViT-B to ViT-L (Appendix~\ref{sec:vitb-regime}), parameter-efficient adaptation of VoCo with different adapter, decoder width, and LoRA settings (Tables~\ref{tab:voco-peft}, \ref{tab:cmax-vjepa}, and~\ref{tab:cmax-dino}), per-organ data-regime analyses on WORD and AMOS-CT (Tables~\ref{tab:sweep-word} and~\ref{tab:sweep-amos}), and computational efficiency analysis (Appendix~\ref{sec:efficiency}).

%% file: tables/datasets.tex
\begin{table*}[!t]
\centering
\caption{\textbf{Evaluation benchmark.} Left: anatomical coverage of the benchmark. Right: the 15 CT, CBCT, and MRI datasets used in this study, where ``Vol.'' denotes the number of volumes in each dataset. D1 to D13 constitute the primary benchmark, while D14 and D15 are used for development, including architecture exploration and ablation studies.}
\begin{minipage}[c]{0.42\textwidth}
    \centering
    \includegraphics[width=0.9\linewidth]{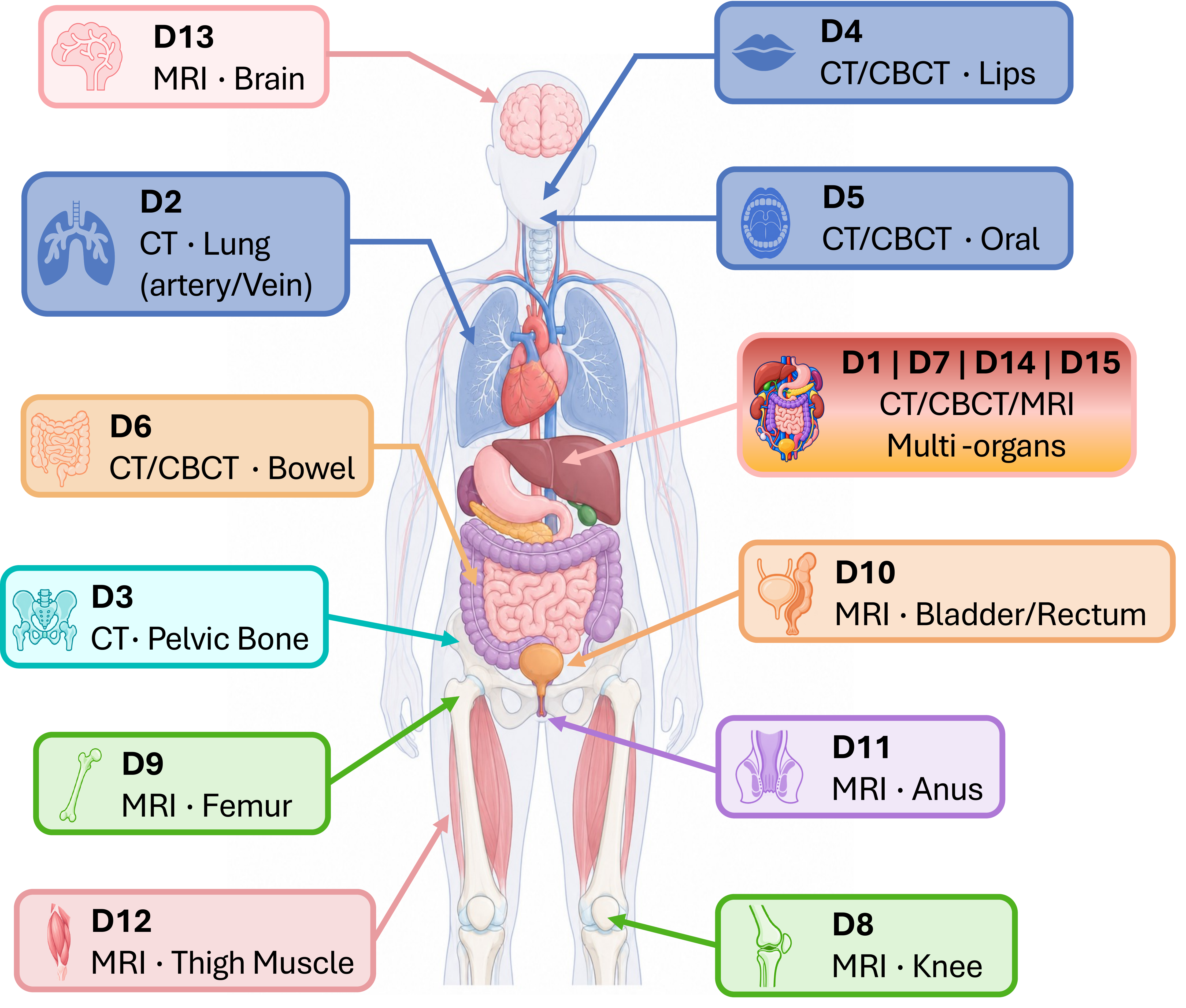}
\end{minipage}\hfill
\begin{minipage}[c]{0.56\textwidth}
    \fontsize{6}{7.2}\selectfont
    \setlength{\tabcolsep}{3pt}
    \renewcommand{\arraystretch}{1.4}
    \begin{tabular}{@{}>{\centering\arraybackslash}m{0.055\linewidth} >{\raggedright\arraybackslash}m{0.115\linewidth} >{\raggedright\arraybackslash}m{0.19\linewidth} >{\raggedright\arraybackslash}m{0.125\linewidth} >{\centering\arraybackslash}m{0.055\linewidth} >{\raggedright\arraybackslash}m{\dimexpr 0.46\linewidth-30pt\relax}@{}}
        \rowcolor{dsHead}
        \textbf{ID} & \textbf{Modality} & \textbf{Dataset} & \textbf{Region} & \textbf{Vol.} & \textbf{Labels} \\
        D1 & CT/CBCT & Private & Abdomen & 194 & Liver (Liv), spleen (Spl), stomach (Sto), pancreas (Pan), gallbladder (Gall) \\
        \rowcolor{dsAlt}
        D2 & CT & HiPaS~\cite{hipas} & Lung & 250 & Pulmonary artery (Art) \& vein (Vein) \\
        D3 & CT & PENGWIN~\cite{pengwin} & Pelvis & 340 & Pelvic bone fragments (Bone) \\
        \rowcolor{dsAlt}
        D4 & CT/CBCT & Private & Head \& Neck & 442 & Lips (Lip) \\
        D5 & CT/CBCT & Private & Head \& Neck & 441 & Oral cavity (Oral) \\
        \rowcolor{dsAlt}
        D6 & CBCT & Private & Abd./Pelvis & 309 & Large bowel (LgB), sigmoid colon (Sig), small bowel \& duodenum (SmB) \\
        D7 & CT & WORD~\cite{word} & Abdomen & 120 & Abdominal organs (16) \\
        \rowcolor{dsAlt}
        D8 & MRI & OAIZIB~\cite{oaizib} & Knee & 507 & Femur (Fem), tibia (Tib), patella (Pat), femoral \& tibial cartilage (FemC, TibC) \\
        D9 & MRI & Private & Pelvis & 210 & Femur head left (FHL), right (FHR) \\
        \rowcolor{dsAlt}
        D10 & MRI & Private & Pelvis & 715 & Bladder (Bla), rectum (Rec) \\
        D11 & MRI & Private & Pelvis & 700 & Anus (Anu) \\
        \rowcolor{dsAlt}
        D12 & MRI & HuashanMyo~\cite{huashanmyo} & Thigh & 132 & Thigh muscle (Myo) \\
        D13 & MRI & MSD Hippo.~\cite{msd} & Brain & 260 & Hippocampus anterior (Ant), posterior (Post) \\
        \rowcolor{dsSection}\multicolumn{6}{@{}l@{}}{\textbf{Development datasets (excluded from the primary benchmark)}} \\
        \rowcolor{dsAlt}
        D14 & CT & AMOS-CT~\cite{amos} & Abdomen & 300 & Abdominal organs (15) \\
        D15 & MRI & MRISegmenter~\cite{mrisegmenter} & Abdomen & 195 & Abdominal organs (9) \\
    \end{tabular}
\end{minipage}
\label{tab:datasets}
\par\smallskip
\begin{minipage}{\linewidth}
\footnotesize
\textit{Note:} Private datasets (D1, D4--D6, and D9--D11)
are within Siemens Healthineers.
\end{minipage}

\end{table*}

%% file: tables/benchmark.tex
\begin{table}[t]
\footnotesize
\centering
\caption{\textbf{Third-party evaluation on Touchstone.}
SNIP achieves the highest average DSC among the compared methods.}
\setlength{\tabcolsep}{4pt}
\begin{tabular}{lccc}
\toprule
Model & Arch. & Med. Pretrain. & DSC (\%) \\
\midrule
SNIP (V-JEPA) & Transformer & \xmark & \textbf{91.5} \\
\midrule
MedNeXt & CNN & \xmark & 89.2 \\
MedFormer & Hybrid & \xmark & 89.0 \\
STU-Net-B & CNN & \xmark & 89.0 \\
nnU-Net U-Net & CNN & \xmark & 88.9 \\
nnU-Net ResEncL & CNN & \xmark & 88.8 \\
UniSeg & CNN & \cmark & 88.8 \\
Diff-UNet & Hybrid & \xmark & 88.5 \\
LHU-Net & Hybrid & \xmark & 88.0 \\
NexToU & Hybrid & \xmark & 87.8 \\
SegVol & Transformer & \cmark & 87.1 \\
U-Net \& CLIP & Hybrid & \xmark & 87.1 \\
Swin UNETR \& CLIP & Hybrid & \xmark & 86.7 \\
UNesT & Hybrid & \xmark & 84.9 \\
Swin UNETR & Hybrid & \cmark & 84.8 \\
UNETR & Hybrid & \xmark & 83.3 \\
UCTransNet & Hybrid & \xmark & 81.1 \\
SAM-Adapter & Transformer & \xmark & 73.4 \\
\bottomrule
\end{tabular}
\label{tab:benchmark}
\end{table}

%% file: tables/ablation-adapter.tex
\begin{table}[t]
\centering
\small
\caption{\textbf{Comparison of LoRA and ST-Adapter.} Both are evaluated with different decoder designs. Results include 95\% confidence intervals, with 5-shot results averaged over three seeds.}
\setlength{\tabcolsep}{3pt}
\resizebox{\columnwidth}{!}{%
\begin{tabular}{cccccc}
\toprule
\multicolumn{6}{l}{\textit{D14: AMOS-CT, V-JEPA, DSC}} \\
Adapter & Multi-scale & Proto. & 5-shot & 20-shot & full \\
\midrule
LoRA & \xmark & \xmark & \ci{0.728}{.018} & \ci{0.860}{.017} & \ci{0.906}{.009} \\
LoRA & \cmark & \xmark & \ci{0.731}{.019} & \ci{0.864}{.016} & \ci{0.905}{.010} \\
LoRA & \cmark & \cmark & \ci{0.728}{.020} & \ci{0.858}{.017} & \ci{0.905}{.009} \\
ST-Adapter & \xmark & \xmark & \ci{0.765}{.017} & \ci{0.876}{.015} & \ci{0.913}{.008} \\
ST-Adapter & \cmark & \xmark & \ci{0.769}{.016} & \ci{0.877}{.015} & \ci{0.913}{.008} \\
ST-Adapter & \cmark & \cmark & \ci{\textbf{0.790}}{.015} & \ci{\textbf{0.880}}{.015} & \ci{\textbf{0.913}}{.008} \\
\midrule
\multicolumn{6}{l}{\textit{D15: MRISegmenter, V-JEPA, DSC}} \\
Adapter & Multi-scale & Proto. & 5-shot & 20-shot & full \\
\midrule
LoRA & \xmark & \xmark & \ci{0.921}{.013} & \ci{0.960}{.006} & \ci{0.968}{.005} \\
LoRA & \cmark & \xmark & \ci{0.923}{.012} & \ci{0.961}{.006} & \ci{0.968}{.005} \\
LoRA & \cmark & \cmark & \ci{0.919}{.014} & \ci{0.960}{.006} & \ci{0.968}{.005} \\
ST-Adapter & \xmark & \xmark & \ci{0.922}{.014} & \ci{0.962}{.007} & \ci{0.970}{.005} \\
ST-Adapter & \cmark & \xmark & \ci{0.925}{.014} & \ci{0.962}{.007} & \ci{0.970}{.004} \\
ST-Adapter & \cmark & \cmark & \ci{\textbf{0.931}}{.015} & \ci{\textbf{0.962}}{.008} & \ci{\textbf{0.970}}{.004} \\
\bottomrule
\end{tabular}%
}
\label{tab:ablation-adapter}
\end{table}

%% file: tables/decoder-width.tex
\begin{table}[t]
\centering
\caption{\textbf{Effect of decoder capacity on AMOS-CT.} SNIP achieves comparable DSC across decoder widths. Results include 95\% confidence intervals, with 5-shot averaged over three seeds.}
\footnotesize
\setlength{\tabcolsep}{3pt}
\resizebox{\columnwidth}{!}{%
\begin{tabular}{lccccc}
\toprule
$C_{\max}$ & \makecell{Decoder\\Param.} & \makecell{Train.\\Param.} & 5-shot & 20-shot & full \\
\midrule
8   & 0.05\,M & 3.7M & \ci{0.792}{.014} & \ci{0.882}{.014} & \ci{0.910}{.008} \\
32  & 0.42\,M & 4.1M & \ci{0.793}{.015} & \ci{0.878}{.015} & \ci{0.912}{.009} \\
128 & 1.34\,M & 5.0M & \ci{0.790}{.015} & \ci{0.880}{.015} & \ci{0.913}{.008} \\
256 & 3.75\,M & 7.4M & \ci{0.794}{.015} & \ci{\textbf{0.883}}{.013} & \ci{\textbf{0.914}}{.008} \\
320 & 8.33\,M & 12.0M & \ci{\textbf{0.797}}{.013} & \ci{0.881}{.015} & \ci{\textbf{0.914}}{.008} \\
\bottomrule
\end{tabular}
}
\label{tab:decoder-width}
\end{table}

%% file: sec/6_conclusion.tex
\section{Conclusion \& Limitations}
\label{sec:conclusion}
In this paper, we introduce SNIP, a scalable and lightweight framework for adapting natural image and video foundation models to 3D medical segmentation. With approximate 5M trainable parameters, SNIP matches or surpasses task-specific and medical-pretrained foundation models across diverse modalities and data regimes. Our study further reveals that the benefit of medical pretraining depends on modality and supervision level, and may not be necessary when sufficient labeled data are available. Overall, SNIP provides a competitive and scalable alternative for diverse volumetric medical segmentation tasks.

\paragraph{Limitations \& Future Work.}
Although our study demonstrates strong potential for adapting natural image and video foundation models to 3D medical segmentation, we view SNIP as a starting point rather than a final design. Future directions include exploring more efficient adaptation mechanisms, improving long-range volumetric modeling, and reducing computational costs through token pruning and feature compression.

%% file: sec/X_suppl.tex
\section*{Supplementary Contents}
\begingroup
\small
\newcommand{\suppentry}[2]{\noindent\hyperref[#1]{\ref*{#1}.~#2}\par}
\newcommand{\suppsubentry}[2]{\noindent\hspace*{1em}\hyperref[#1]{\ref*{#1}.~#2}\par}
\suppentry{sec:suppl-details}{Implementation Details}
\suppentry{sec:suppl-data}{Datasets}
\suppentry{sec:suppl-baselines}{Baselines}
\suppentry{sec:suppl-quant}{Additional Quantitative Comparisons}
\suppsubentry{sec:suppl-20shot}{20-shot Quantitative Results}
\suppsubentry{sec:suppl-5shot}{5-shot Quantitative Results}
\suppsubentry{sec:suppl-full}{Full Data Quantitative Results}
\suppentry{sec:suppl-analysis}{Ablations and Further Analysis}
\suppsubentry{sec:suppl-ablation}{Ablation study}
\suppsubentry{sec:vitb-regime}{Effect of V-JEPA backbone size}
\suppsubentry{sec:suppl-word-amos}{Quantitative Results on WORD and AMOS-CT}
\suppsubentry{sec:suppl-voco}{Parameter-efficient adaptation of the VoCo backbone}
\suppsubentry{sec:cmax}{Decoder width ($c_{\max}$)}
\suppsubentry{sec:efficiency}{Computational efficiency}
\suppentry{sec:suppl-viz}{Qualitative Visualizations}
\endgroup
\medskip

\section{Implementation Details}
\label{sec:suppl-details}
\textbf{Trainable components.} The pretrained backbone remains frozen throughout training. We only optimize the ST-Adapters, multi-scale decoder, and prototype branch. These lightweight modules introduce only a few million trainable parameters, providing a scalable solution that can be efficiently adapted across diverse medical imaging modalities and segmentation tasks.

\textbf{Backbones and input resolution.} We primarily use the released DINOv3 ViT-B/16 and V-JEPA~2.1 ViT-B/16 checkpoints as frozen backbones. Both use a patch size of 16, an embedding dimension of $C_e=768$, and $L=12$ transformer blocks. DINOv3 processes each slice independently at $224\times224$, while V-JEPA processes the full volume at $384\times384$ and treats the depth dimension as the temporal axis with a tubelet stride of $t=2$.

\textbf{ST-Adapter.} We adapt ST-Adapter~\cite{stadapter} to each of the $12$ backbone blocks. We use a reduction ratio of $r=4$, giving a bottleneck dimension of $C_e/r=192$. A depthwise $3\times1\times1$ convolution is used to capture local information along the depth dimension, followed by GELU and an up projection back to the original embedding dimension.

\textbf{Decoder.} We follow the nnUNet 3D convolutional decoder design with five stages that progressively fuse projected backbone features and upsample them to the input resolution. For \textbf{V-JEPA}, we use intermediate features from transformer blocks $(2,5,8,11)$, together with their corresponding LayerNorm outputs. These four features are fused at the four coarser decoder stages, while the final stage only upsamples and refines the decoder features to the full resolution. For \textbf{DINOv3}, we extract features from five blocks $(0,2,5,8,11)$, so each decoder stage receives a projected backbone feature. We use $c_{\max}=128$ as the default maximum channel width. To study the effect of decoder capacity, we vary $c_{\max}$ from $320$ down to $8$, with the per-stage channel widths listed in \cref{tab:cmax-widths}. Deep supervision is applied at all five decoder scales.

\textbf{Optimization.} We use the AdamW optimizer and separate learning rates for the decoder and adapter, setting to $10^{-3}$ and $10^{-4}$, respectively. We use a weight decay of $0.01$ and gradient norm clipping at $12$. The learning rate is linearly warmed up for the first $50$ epochs, followed by polynomial decay with an exponent of $0.9$. Following the nnUNet training schedule, all models are trained for $1000$ epochs, with $250$ iterations per epoch for full data training and $100$ iterations per epoch for the few-shot settings.

\input{tables/cmax-widths}

\textbf{Loss and deep supervision.} We follow the nnUNet loss design, combining Dice and cross-entropy losses, at all deep-supervision scales. The losses are weighted geometrically as $[1,\tfrac{1}{2},\tfrac{1}{4},\tfrac{1}{8},\tfrac{1}{16}]$.

\textbf{Patching, batching, and augmentation.} We follow the default nnUNet planner for task-specific preprocessing, patch size, batch size, and data augmentation.

\textbf{Prototype branch.} For runs with the prototype branch, we linearly warm up the prototype loss weight over the first $E_{\mathrm{proto}}=50$ epochs,
\begin{equation}
\lambda_{\mathrm{proto}}(t)
=
\lambda_{\max}
\min\left(1,\frac{t+1}{E_{\mathrm{proto}}}\right),
\end{equation}
where $\lambda_{\max}=0.1$. We use a projection dimension of $d=128$, temperature $\tau=0.1$, and repulsion weight $\beta=1.0$. One learnable prototype is used for each class separately, and the resulting prototype logits are fused into the decoder output via learnable gates.

\textbf{Multiple data regimes.} We evaluate 5-shot, 20-shot, and full-data settings using 5, 20, and all available labeled training volumes, respectively. All settings are evaluated on the same held-out test set for each dataset.

\textbf{Inference.} We follow the standard nnUNet inference protocol using sliding window prediction with $50\%$ overlap and Gaussian weighting. Test-time augmentation is applied using nnUNet's default axis mirroring.

\textbf{Training procedure.} \Cref{alg:train} summarizes one training step of SNIP.

\begin{algorithm}[t]
\caption{SNIP training step}
\label{alg:train}
\begin{algorithmic}[1]

\Statex \textbf{Model:} frozen backbone $f_\theta$, ST-Adapters $A_\phi$,
feature projections $\{\mathbf{P}_l\}$, decoder $D_\psi$,
prototype branch $P_\omega$, and learnable gate $\boldsymbol{\alpha}$

\Statex \textbf{Input:} volume $\mathbf{x}$, ground truth $\mathbf{y}$, epoch $t$

\State $\{\tilde{\mathbf{Z}}_l\}
\gets f_\theta(\mathbf{x};A_\phi)$
\Comment{encode volume with frozen backbone and trainable adapters}

\For{each selected feature level $l$}
    \State $\hat{\mathbf{Z}}_l
    \gets \mathbf{P}_l(\tilde{\mathbf{Z}}_l)$
    \Comment{project encoded features to decoder width}
\EndFor

\State $\mathbf{H}_{L+1}\gets\hat{\mathbf{Z}}_L$

\For{$l=L,\ldots,1$}
    \State $\mathbf{H}_l
    \gets
    \operatorname{Conv}
    \left(
    \operatorname{Upsample}(\mathbf{H}_{l+1})
    \,\Vert\,
    \hat{\mathbf{Z}}_l
    \right)$
    \Comment{upsample and fuse backbone features}

    \State $P_{\mathrm{dec}}^{(l)}
    \gets \operatorname{Head}_l(\mathbf{H}_l)$
\EndFor

\State $P_{\mathrm{proto}}
\gets P_\omega(\tilde{\mathbf{Z}}_L)$
\Comment{prototype logits at the token grid}

\For{each decoder scale $s$}
    \State $P_{\mathrm{fused}}^{(s)}
    \gets
    P_{\mathrm{dec}}^{(s)}
    +
    \boldsymbol{\alpha}
    \odot
    \operatorname{Resize}_s(P_{\mathrm{proto}})$
\EndFor

\State $\mathcal{L}_{\mathrm{seg}}
\gets
\sum_s w_s
\left[
\mathcal{L}_{\mathrm{Dice}}
(P_{\mathrm{fused}}^{(s)},\mathbf{y}_s)
+
\mathcal{L}_{\mathrm{CE}}
(P_{\mathrm{fused}}^{(s)},\mathbf{y}_s)
\right]$

\State $\mathcal{L}_{\mathrm{proto}}
\gets
\lambda_{\mathrm{proto}}(t)
\left(
\mathcal{L}_{\mathrm{ce}}^{\mathrm{proto}}
+
\beta\mathcal{L}_{\mathrm{rep}}
\right)$

\State $\mathcal{L}_{\mathrm{proto}}^{\mathrm{seg}}
\gets
\mathcal{L}_{\mathrm{Dice}}
(P_{\mathrm{proto}},\mathbf{y}_{\mathrm{tok}})
+
\mathcal{L}_{\mathrm{CE}}
(P_{\mathrm{proto}},\mathbf{y}_{\mathrm{tok}})$

\State $\mathcal{L}
\gets
\mathcal{L}_{\mathrm{seg}}
+
\mathcal{L}_{\mathrm{proto}}
+
\gamma\mathcal{L}_{\mathrm{proto}}^{\mathrm{seg}}$

\State update $A_\phi$, $\{\mathbf{P}_l\}$, $D_\psi$, $P_\omega$,
and $\boldsymbol{\alpha}$ with AdamW
\Comment{$\theta$ remains frozen}

\end{algorithmic}
\end{algorithm}

\section{Datasets}
\label{sec:suppl-data}
Our benchmark includes $15$ datasets (D1 to D15) spanning CT, CBCT, and MRI across the head and neck, lung, abdomen, pelvis, thigh, knee, and brain. D1 to D13 are used for evaluation, while D14 and D15 are used for architecture exploration and ablation studies. All public and in-house datasets are described below. For each dataset, we use a fixed held-out test set and split the remaining volumes into training and validation sets at approximately a ratio of $4{:}1$. The same test set is used for the full-data, $20$-shot, and $5$-shot settings, which differ only in the number of training volumes. \Cref{tab:suppl-splits} reports the exact split for each dataset.

\input{tables/suppl-splits}

\paragraph{D1 (Private, CT/CBCT abdomen).} This in-house abdominal dataset includes both CT and CBCT scans. Five abdominal organs are annotated, including the liver, spleen, stomach, pancreas, and gallbladder. We use $133$ training, $33$ validation, and $28$ test volumes.

\paragraph{D2 (HiPaS, CT lung).} HiPaS is a public thoracic CT dataset for pulmonary vasculature segmentation~\cite{hipas}, with separate labels for the pulmonary artery and vein. The thin branching vessels and the similar appearance of arteries and veins near the hilum make it a challenging small structure segmentation task. We use $184$ training, $46$ validation, and $20$ test volumes.

\paragraph{D3 (PENGWIN, CT pelvis).} PENGWIN is a public pelvic CT dataset for fractured pelvic bone segmentation~\cite{pengwin}. We merge the original fragment annotations into a single bone class to segment the pelvic bone, including displaced fragments and fracture regions. We use $260$ training, $40$ validation, and $40$ test volumes.

\paragraph{D4 (Private, CT/CBCT head \& neck).} This in-house head and neck CT/CBCT dataset is annotated for the lips. The lips are a small and highly deformable soft tissue structure with low contrast against the surrounding regions, making precise boundary segmentation challenging. CBCT artifacts further increase the difficulty. We use $280$ training, $70$ validation, and $92$ test volumes.

\paragraph{D5 (Private, CT/CBCT head \& neck).} This in-house head and neck CT/CBCT dataset is annotated for the oral cavity. The target is mainly defined by soft tissue boundaries and air interfaces. We use $280$ training, $70$ validation, and $91$ test volumes.

\paragraph{D6 (Private, CBCT abdomen/pelvis).} This in-house CBCT dataset includes three bowel structures: the large bowel, sigmoid colon, and a combined small bowel and duodenum class. Bowel segmentation is challenging due to large variations in appearance and shape. We use $230$ training, $58$ validation, and $21$ test volumes.

\paragraph{D7 (WORD, CT abdomen).} WORD is a public abdominal CT dataset with $16$ organ labels~\cite{word}. We use $80$ training, $20$ validation, and $20$ test volumes.

\paragraph{D8 (OAIZIB, MRI knee).} OAIZIB is a public knee MRI dataset from an osteoarthritis cohort~\cite{oaizib}, with five annotated structures including femur, tibia, patella, femoral cartilage, and tibial cartilage. We use $323$ training, $81$ validation, and $103$ test volumes.

\paragraph{D9 (Private, MRI pelvis).} This in-house pelvic MRI dataset includes annotations for the left and right femoral heads. We use $134$ training, $34$ validation, and $42$ test volumes.

\paragraph{D10 (Private, MRI pelvis).} This in-house pelvic MRI dataset is annotated for the bladder and rectum. Both structures show large variations in size, filling, and shape across patients, making them challenging targets for segmentation. We use $503$ training, $126$ validation, and $86$ test volumes.

\paragraph{D11 (Private, MRI pelvis).} This in-house pelvic MRI dataset is annotated for the anus. We use $492$ training, $124$ validation, and $84$ test volumes.

\paragraph{D12 (HuashanMyo, MRI thigh).} HuashanMyo is a public thigh MRI dataset~\cite{huashanmyo}. We merge the original muscle labels into a single thigh muscle class. We use $74$ training, $18$ validation, and $40$ test volumes.

\paragraph{D13 (MSD Hippocampus, MRI brain).} MSD Hippocampus is a public brain MRI dataset from the Medical Segmentation Decathlon~\cite{msd}, with labels for the anterior and posterior hippocampus. We use $168$ training, $42$ validation, and $50$ test volumes.

\paragraph{D14 (AMOS-CT, CT abdomen).} AMOS-CT is a public abdominal CT dataset with $15$ organ labels~\cite{amos}. We use it as a development dataset for architecture exploration and ablation studies. We use $200$ training, $50$ validation, and $50$ test volumes.

\paragraph{D15 (MRISegmenter, MRI abdomen).} MRISegmenter is a public abdominal MRI dataset with $9$ organ labels~\cite{mrisegmenter}. We use it as an MRI development dataset for architecture exploration and ablation studies, complementary to AMOS-CT. We use $108$ training, $27$ validation, and $60$ test volumes.

\section{Baselines}
\label{sec:suppl-baselines}
We compare against 11 baselines from three groups: 3D models trained from scratch, 2D natural image foundation models adapted to medical segmentation, and 3D medical foundation models pretrained on large CT and/or MRI datasets. For each baseline, we follow the official training settings and use the released pretrained weights when available. All methods are trained and evaluated using the same dataset splits as SNIP (\cref{tab:suppl-splits}).

\paragraph{nnUNet~\cite{isensee2021nnunet}}is a widely used baseline for 3D medical image segmentation. We use its 3D configuration, which automatically determines preprocessing, target spacing, patch size, and network settings for each dataset. The model is trained from scratch without pretraining and remains a strong baseline across different modalities and segmentation tasks.

\paragraph{MedNeXt~\cite{mednext}}is a 3D convolutional segmentation network based on the ConvNeXt design. It uses large kernel depthwise convolutions and residual up and downsampling blocks, with its training framework built on nnUNet. We train MedNeXt from scratch without pretrained initialization.

\paragraph{Med-SA~\cite{medsa}}adapts the 2D Segment Anything Model to medical image segmentation using lightweight adapters. For 3D volumes, it introduces Space-Depth Transpose to incorporate information across the depth dimension while keeping most of the pretrained SAM parameters frozen. It provides a parameter-efficient baseline for adapting a natural image foundation model to volumetric medical segmentation.

\paragraph{3DSAM-Adapter~\cite{3dsamadapter}}adapts SAM from 2D to 3D volumetric medical segmentation using parameter-efficient spatial adapters. It modifies the image encoder, prompt encoder, and mask decoder to support volumetric inputs while keeping most pretrained SAM parameters frozen. It provides a baseline for adapting a 2D natural image foundation model to 3D medical segmentation.

\paragraph{SegDINO~\cite{segdino}}adapts a frozen DINOv3 backbone to medical image segmentation using a lightweight decoder. It extracts features from multiple transformer layers and predicts 2D segmentation masks, with volumetric data processed slice-wise. The backbone remains frozen during the training.

\paragraph{STU-Net~\cite{stunet}}is a scalable 3D segmentation model pretrained on large-scale annotated CT data using supervised learning. The pretrained model is then fine-tuned for downstream segmentation tasks, providing a strong baseline for evaluating the benefit of large-scale CT pretraining.

\paragraph{VoCo~\cite{voco}}is a 3D medical foundation model pretrained on large-scale CT data using self-supervised volume contrastive learning. The pretrained model is then finetuned for downstream segmentation tasks, representing a strong medical self-supervised pretraining baseline.

\paragraph{VISTA3D~\cite{vista3d}}is a large 3D CT segmentation foundation model trained on large-scale annotated CT data. It supports both automatic and interactive segmentation across a wide range of anatomical structures. It provides a large-scale CT-pretrained baseline in our comparison.

\paragraph{SwinUNETR~\cite{swinunetr}}is a 3D segmentation model with a hierarchical Swin Transformer encoder and a UNETR-style decoder. The encoder is pretrained on medical volumes using self-supervised learning and then fine-tuned for downstream segmentation tasks. It provides a transformer-based medical pretraining baseline in our comparison.

\paragraph{MARS~\cite{mars}}is a 3D MRI foundation model pretrained on a large multi-sequence MRI collection spanning multiple anatomical regions. It learns general MRI representations that are then finetuned for downstream tasks, providing an MRI-pretrained baseline in our comparison.

\paragraph{3DINO~\cite{3dino}}is a 3D medical foundation model obtained by continued self-supervised pretraining of a natural image DINO backbone on large-scale CT and MRI data. It provides a baseline for evaluating continued medical pretraining across multiple imaging modalities.

\section{Additional Quantitative Comparisons}
\label{sec:suppl-quant}
We provide additional per-task and per-label comparisons for the full data, 20-shot and 5-shot settings, including both DSC and NSD. Additional analyses on data regimes, parameter efficiency, and computational efficiency are provided in Appendix~\ref{sec:suppl-analysis}.

\subsection{20-shot Quantitative Results}
\label{sec:suppl-20shot}
Tables~\ref{tab:main} and~\ref{tab:main-nsd} report the comparison for each dataset in the 20-shot setting using DSC and NSD, respectively. With only 5M trainable parameters, SNIP with V-JEPA achieves the best overall DSC of 0.798 (average rank 2.9) and the best overall NSD of 0.810 (average rank 2.5), with strong performance across both CT/CBCT and MRI tasks.

\input{tables/main}

\input{tables/main-nsd}

\subsection{5-shot Quantitative Results}
\label{sec:suppl-5shot}
Tables~\ref{tab:main-5shot} and~\ref{tab:main-nsd-5shot} report the per-dataset comparison in the 5-shot setting using DSC and NSD, respectively. With only 5M trainable parameters, SNIP with V-JEPA achieves the best overall DSC of 0.728 with an average rank of 3.3, and the best overall NSD of 0.738 with an average rank of 3.0, showing strong performance across both CT/CBCT and MRI tasks.

\input{tables/main-5shot}

\input{tables/main-nsd-5shot}

\subsection{Full Data Quantitative Results}
\label{sec:suppl-full}
Tables~\ref{tab:main-full} and~\ref{tab:main-nsd-full} present the full data performance for each dataset using DSC and NSD, respectively. SNIP with V-JEPA achieves the best overall performance with only 5M trainable parameters, reaching a DSC of 0.857 with an average rank of 2.8 and an NSD of 0.873 with an average rank of 2.6, showing strong performance across both CT/CBCT and MRI tasks.

\input{tables/main-full}

\input{tables/main-nsd-full}

\section{Ablations and Further Analysis}
\label{sec:suppl-analysis}

\subsection{Ablation study}
\label{sec:suppl-ablation}
Table~\ref{tab:ablation} reports the ablation study on the development datasets AMOS-CT (D14) and MRISegmenter (D15) using the V-JEPA backbone, evaluating the contribution of each SNIP design component.

\subsection{Effect of V-JEPA backbone size}
\label{sec:vitb-regime}
Table~\ref{tab:vitb-regime} compares SNIP using V-JEPA ViT-B and ViT-L backbones on three tasks: D1 CT/CBCT abdomen, D10 MRI pelvis, and D12 MRI thigh muscle. We evaluate 5-shot, 20-shot, and full-data settings. Both backbones use the same SNIP configuration with the $c_{\max}{=}128$ decoder, ST-Adapter, and prototype branch. We report the DSC for each task with $95\%$ confidence intervals.

\subsection{Quantitative Results on WORD and AMOS-CT}
\label{sec:suppl-word-amos}
Tables~\ref{tab:sweep-word} and~\ref{tab:sweep-amos} report the quantitative results on WORD and AMOS-CT across different data regimes for each label. These tables provide a more detailed view of the organ-level trends discussed in the main paper. For a fair comparison, we exclude methods that use WORD or AMOS-CT during pretraining.

\input{tables/sweep-word}

\input{tables/sweep-amos}

\subsection{Parameter-efficient adaptation of the VoCo backbone}
\label{sec:suppl-voco}

Table~\ref{tab:voco-peft} compares different parameter-efficient adaptation strategies for VoCo, one of the strongest medical-pretrained baselines in our benchmark. We note that the LoRA and DecLoRA variants are introduced by us for this analysis and are not part of the official VoCo pipeline. We evaluate full end-to-end finetuning (\emph{full finetune}), decoder finetuning with LoRA adaptation of the frozen encoder (\emph{DecLoRA}), and LoRA adaptation with the backbone otherwise frozen (\emph{LoRA}). DecLoRA achieves performance closest to full finetuning with substantially fewer trainable parameters, while LoRA shows a larger performance drop with a much smaller trainable budget. However, all VoCo variants remain below SNIP across the three data regimes. Even full VoCo finetuning does not match SNIP with V-JEPA backbone, which achieves higher overall DSC. Notably, V-JEPA backbone is not pretrained on any medical data, whereas VoCo is pretrained on large-scale CT. These results further show the effectiveness of our lightweight adaptation compared with parameter-efficient adaptation of a strong CT pretrained backbone.

\input{tables/voco-peft}

\subsection{Decoder width ($c_{\max}$)}
\label{sec:cmax}
\begin{figure}[p]
\centering
\includegraphics[width=0.82\columnwidth]{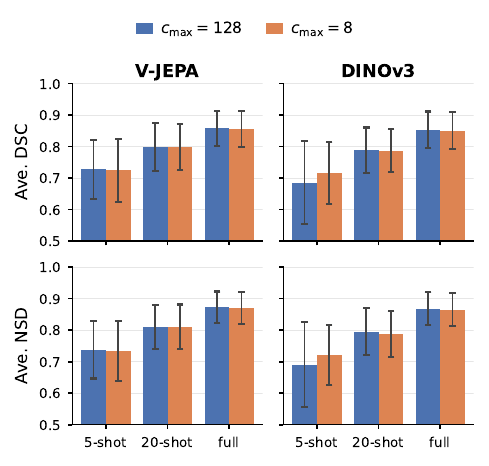}
\caption{\textbf{Effect of decoder width on average performance.} Average DSC and NSD are reported across the 11 tasks for $c_{\max}=128$ and $c_{\max}=8$ under 5-shot, 20-shot, and full-data training, using V-JEPA and DINOv3 backbones. Error bars show the $95\%$ confidence intervals from $5000$ bootstrap resamples. The two decoder widths achieve similar performance overall, except for the DINOv3 5-shot setting.}
\label{fig:cmax-bars}
\end{figure}

Figure~\ref{fig:cmax-bars} compares different decoder widths for the V-JEPA and DINOv3 backbones. All decoder variants follow the same architecture and differ only in their channel widths. The default $c_{\max}=128$ and narrow $c_{\max}=8$ settings achieve similar performance at both 20-shot and full-data training. This further shows that decoder capacity has only a limited effect on segmentation performance given the well-adapted encoder features. The bar values correspond to the \emph{Ave.} columns in Tables~\ref{tab:cmax-vjepa} and~\ref{tab:cmax-dino}.

\input{tables/cmax-vjepa}

\input{tables/cmax-dino}

\subsection{Computational efficiency}
\label{sec:efficiency}
Table~\ref{tab:efficiency} compares the computational cost of SNIP and the CNN baselines under the same setting, reporting total and trainable parameters, per-patch GFLOPs, peak memory, and inference latency. With the ViT-B backbone kept frozen, SNIP uses only 5M trainable parameters, substantially fewer than nnUNet, STUNet, and MedNeXt. The main computational overhead comes from processing the full backbone at its native $384\times384$ resolution, which leads to higher FLOPs and inference time than the CNN baselines, especially for V-JEPA with spatiotemporal attention.

\section{Qualitative Visualizations}
\label{sec:suppl-viz}
\begin{figure*}[tp]
\centering
\includegraphics[height=0.92\textheight]{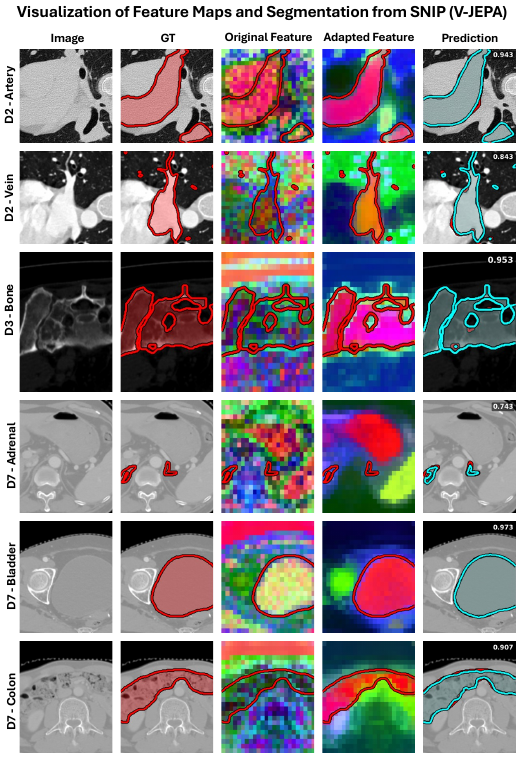}
\caption{\textbf{Qualitative feature maps and segmentations from SNIP with V-JEPA.} For representative structures across different datasets, we show the input slice, ground truth, PCA visualization of the frozen V-JEPA features (\emph{Original Feature}), the corresponding ST-Adapter adapted features (\emph{Adapted Feature}), and the final prediction. Dataset labels used in Figures~\ref{fig:vjepa-viz}--\ref{fig:vjepa-viz6}: D2, HiPaS pulmonary artery/vein (CT); D3, PENGWIN pelvic bone (CT); D7, WORD abdominal organs (CT); D8, OAI-ZIB knee (MRI); D12, thigh muscle (MRI); D13, MSD Hippocampus (MRI); and D14, AMOS abdominal organs (CT).}
\label{fig:vjepa-viz}
\end{figure*}

\begin{figure*}[tp]
\centering
\includegraphics[height=0.92\textheight]{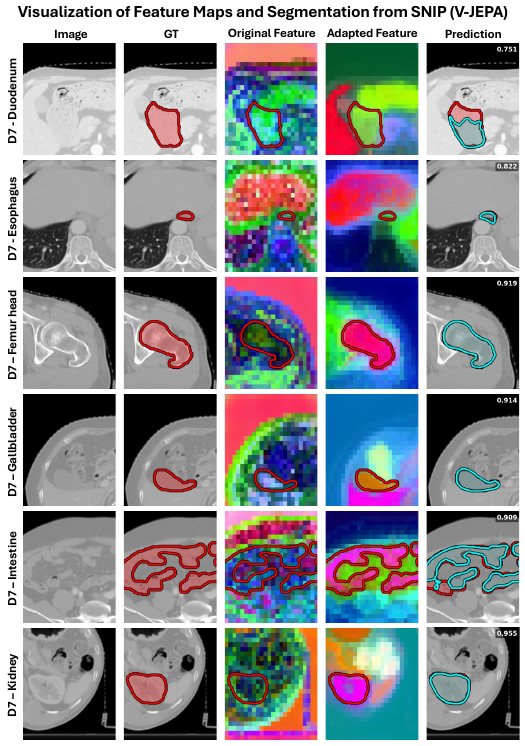}
\caption{\textbf{Qualitative feature maps and segmentations from SNIP
(V-JEPA), continued.} From left to right: the input slice, the ground-truth mask, a PCA projection of the \emph{frozen} V-JEPA encoder features (\emph{Original Feature}), the same features after ST-Adapter adaptation (\emph{Adapted Feature}), and our predicted segmentation. Structures shown
(top to bottom), all from the WORD abdominal CT dataset (D7): duodenum,
esophagus, femoral head, gallbladder, intestine, and kidney.}
\label{fig:vjepa-viz2}
\end{figure*}

\begin{figure*}[tp]
\centering
\includegraphics[height=0.92\textheight]{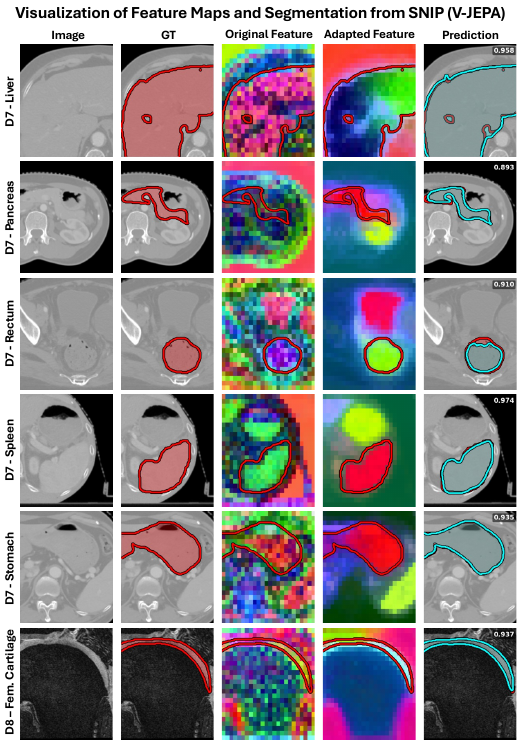}
\caption{\textbf{Qualitative feature maps and segmentations from SNIP
(V-JEPA), continued.} From left to right: the input slice, the ground-truth mask, a PCA projection of the \emph{frozen} V-JEPA encoder features (\emph{Original Feature}), the same features after ST-Adapter adaptation (\emph{Adapted Feature}), and our predicted segmentation. Structures shown
(top to bottom): WORD abdominal CT (D7) liver, pancreas, rectum, spleen, and
stomach, followed by the OAI-ZIB knee MRI (D8) femoral cartilage.}
\label{fig:vjepa-viz3}
\end{figure*}

\begin{figure*}[tp]
\centering
\includegraphics[height=0.92\textheight]{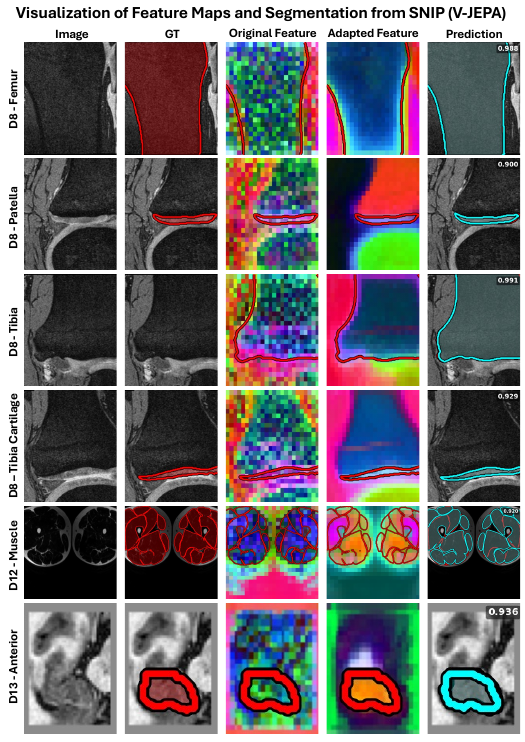}
\caption{\textbf{Qualitative feature maps and segmentations from SNIP
(V-JEPA), continued.} From left to right: the input slice, the ground-truth mask, a PCA projection of the \emph{frozen} V-JEPA encoder features (\emph{Original Feature}), the same features after ST-Adapter adaptation (\emph{Adapted Feature}), and our predicted segmentation. Structures shown
(top to bottom): OAI-ZIB knee MRI (D8) femur, patella, tibia, and tibial
cartilage; thigh muscle MRI (D12); and the MSD Hippocampus MRI (D13) anterior
hippocampus.}
\label{fig:vjepa-viz4}
\end{figure*}

\begin{figure*}[tp]
\centering
\includegraphics[height=0.92\textheight]{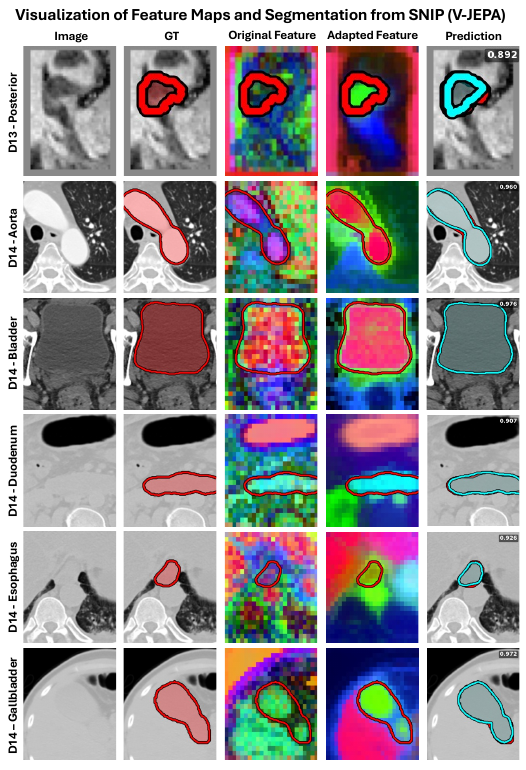}
\caption{\textbf{Qualitative feature maps and segmentations from SNIP
(V-JEPA), continued.} From left to right: the input slice, the ground-truth mask, a PCA projection of the \emph{frozen} V-JEPA encoder features (\emph{Original Feature}), the same features after ST-Adapter adaptation (\emph{Adapted Feature}), and our predicted segmentation. Structures shown
(top to bottom): MSD Hippocampus MRI (D13) posterior hippocampus, followed by the
AMOS abdominal CT (D14) aorta, bladder, duodenum, esophagus, and gallbladder.}
\label{fig:vjepa-viz5}
\end{figure*}

\begin{figure*}[tp]
\centering
\includegraphics[height=0.92\textheight]{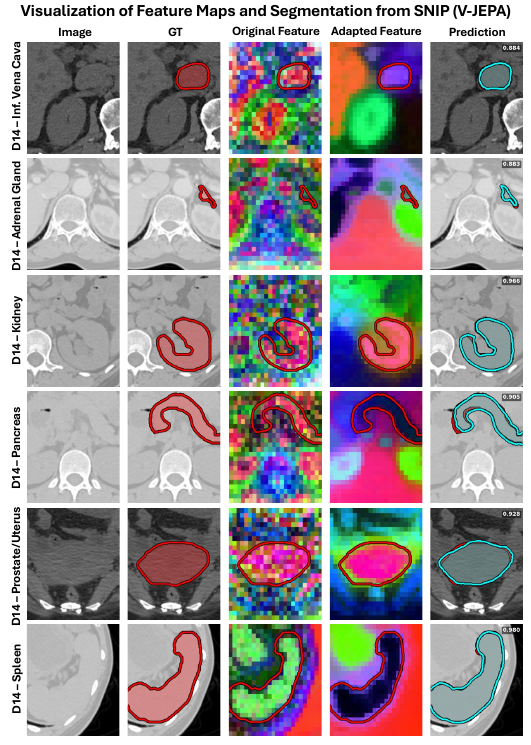}
\caption{\textbf{Qualitative feature maps and segmentations from SNIP
(V-JEPA), continued.} From left to right: the input slice, the ground-truth mask, a PCA projection of the \emph{frozen} V-JEPA encoder features (\emph{Original Feature}), the same features after ST-Adapter adaptation (\emph{Adapted Feature}), and our predicted segmentation. Structures shown
(top to bottom), all from the AMOS abdominal CT dataset (D14): adrenal gland,
inferior vena cava, kidney, pancreas, prostate/uterus, and spleen.}
\label{fig:vjepa-viz6}
\end{figure*}

Figures~\ref{fig:vjepa-viz}--\ref{fig:vjepa-viz6} provide qualitative examples from SNIP with V-JEPA across different datasets and anatomical structures under full data setting. We visualize the frozen V-JEPA features, the corresponding ST-Adapter adapted features, and the final segmentation results to show how the representation changes after volumetric adaptation, and how these changes contribute to the final segmentation quality.

\clearpage
\input{tables/ablation}
\input{tables/vitb-regime}
\input{tables/ablation-adapter-dino}
\input{tables/efficiency}
\input{tables/sweep-brain}
\clearpage

%% file: tables/cmax-widths.tex
\begin{table}[tbp]
\centering
\caption{\textbf{Decoder channel widths and parameter counts under different $c_{\max}$ settings.} The table reports the channel width at each of the five decoder stages, from S1 (finest) to S5 (coarsest), where S5 is capped by $c_{\max}$. ``Decoder Param.'' reports decoder size in millions of parameters, as in Table~\ref{tab:decoder-width}. We use $c_{\max}=128$ as the default setting.}
\setlength{\tabcolsep}{3pt}
\begin{tabular}{@{}lcccccc@{}}
\toprule
$c_{\max}$ & S1 & S2 & S3 & S4 & S5 & \makecell{Decoder\\Param.} \\
\midrule
$320$ & $32$ & $64$ & $128$ & $256$ & $320$ & $8.33$\,M \\
$256$ & $24$ & $48$ & $96$ & $160$ & $256$ & $3.75$\,M \\
$128$ & $16$ & $32$ & $48$ & $96$ & $128$ & $1.34$\,M \\
$32$ & $32$ & $32$ & $32$ & $32$ & $32$ & $0.42$\,M \\
$8$ & $8$ & $8$ & $8$ & $8$ & $8$ & $0.05$\,M \\
\bottomrule
\end{tabular}
\label{tab:cmax-widths}
\end{table}

%% file: tables/suppl-splits.tex
\begin{table}[tbp]
\centering
\caption{\textbf{Dataset labels and splits.} The number of foreground classes and the train, validation, and test volumes for each dataset. The test set is fixed across all data regimes, while the $20$-shot and $5$-shot settings subsample the training set.}
\setlength{\tabcolsep}{4pt}
\resizebox{\columnwidth}{!}{%
\begin{tabular}{@{}llcccc@{}}
\toprule
ID & Source & \#Cls. & Train & Val & Test \\
\midrule
D1 & Private (CT/CBCT) & 5 & 133 & 33 & 28 \\
D2 & HiPaS~\cite{hipas} & 2 & 184 & 46 & 20 \\
D3 & PENGWIN~\cite{pengwin} & 1 & 260 & 40 & 40 \\
D4 & Private (CT/CBCT) & 1 & 280 & 70 & 92 \\
D5 & Private (CT/CBCT) & 1 & 280 & 70 & 91 \\
D6 & Private (CBCT) & 3 & 230 & 58 & 21 \\
D7 & WORD~\cite{word} & 16 & 80 & 20 & 20 \\
D8 & OAIZIB~\cite{oaizib} & 5 & 323 & 81 & 103 \\
D9 & Private (MRI) & 2 & 134 & 34 & 42 \\
D10 & Private (MRI) & 2 & 503 & 126 & 86 \\
D11 & Private (MRI) & 1 & 492 & 124 & 84 \\
D12 & HuashanMyo~\cite{huashanmyo} & 1 & 74 & 18 & 40 \\
D13 & MSD Hippo.~\cite{msd} & 2 & 168 & 42 & 50 \\
\midrule
\multicolumn{6}{@{}l@{}}{\emph{Development datasets}} \\
D14 & AMOS-CT~\cite{amos} & 15 & 200 & 50 & 50 \\
D15 & MRISegmenter~\cite{mrisegmenter} & 9 & 108 & 27 & 60 \\
\bottomrule
\end{tabular}%
}
\label{tab:suppl-splits}
\end{table}

%% file: tables/main.tex
\begin{table*}[tp]
\centering
\caption{\textbf{$20$-shot comparison of SNIP with competing baselines.}
Columns report DSC for each target, together with dataset level averages,
overall average DSC, and average rank. ``Train. Param.'' is the number of
trainable parameters. Bold and underlined values indicate the best and second
best results, respectively. Higher DSC and lower rank indicate better
performance. Color dots mark the method category: \dotScratch 3D from-scratch,
\dotNatural 2D natural image/video foundation model, \dotMedCT 3D medical
foundation model (CT-pretrained), \dotMedMRI 3D medical foundation
model (MRI-pretrained), and \dotMedBoth 3D medical foundation model (CT$+$MRI-pretrained).}
\setlength{\tabcolsep}{2pt}
\resizebox{\textwidth}{!}{%
\begin{tabular}{l c ccccccccccccc cc ccccccccccc cc cc}
\toprule
\makecell[l]{Method\\(20-shot)} & \makecell{Train.\\Param.} & \multicolumn{13}{c}{CT / CBCT} & \multicolumn{2}{c}{CT/CBCT Ave.} & \multicolumn{11}{c}{MRI} & \multicolumn{2}{c}{MRI Ave.} & \multicolumn{2}{c}{Overall} \\
\cmidrule(lr){3-15} \cmidrule(lr){16-17} \cmidrule(lr){18-28} \cmidrule(lr){29-30} \cmidrule(lr){31-32}
& & \multicolumn{5}{c}{D1} & \multicolumn{2}{c}{D2} & \multicolumn{1}{c}{D3} & \multicolumn{1}{c}{D4} & \multicolumn{1}{c}{D5} & \multicolumn{3}{c}{D6} & & & \multicolumn{5}{c}{D8} & \multicolumn{2}{c}{D9} & \multicolumn{2}{c}{D10} & \multicolumn{1}{c}{D11} & \multicolumn{1}{c}{D12} & & & & \\
\cmidrule(lr){3-7} \cmidrule(lr){8-9} \cmidrule(lr){10-10} \cmidrule(lr){11-11} \cmidrule(lr){12-12} \cmidrule(lr){13-15} \cmidrule(lr){18-22} \cmidrule(lr){23-24} \cmidrule(lr){25-26} \cmidrule(lr){27-27} \cmidrule(lr){28-28}
& & Liv & Spl & Sto & Pan & Gall & Art & Vein & Bone & Lip & Oral & LgB & Sig & SmB & DSC & Rank & Fem & FemC & Tib & TibC & Pat & FHL & FHR & Bla & Rec & Anu & Myo & DSC & Rank & DSC & Rank \\
\midrule \dotScratch nnU-Net & 30.7 M & 0.973 & 0.954 & 0.896 & 0.768 & 0.847 & \textbf{0.901} & \underline{0.869} & 0.759 & 0.435 & 0.853 & 0.771 & 0.189 & 0.744 & 0.731 & 6.2 & \underline{0.984} & \underline{0.886} & 0.984 & 0.840 & 0.859 & 0.919 & \underline{0.901} & 0.899 & 0.794 & 0.635 & \underline{0.886} & 0.838 & 5.1 & 0.780 & 5.7 \\
\dotScratch MedNeXt & 17.6 M & 0.964 & 0.947 & 0.908 & 0.763 & 0.669 & 0.885 & 0.853 & 0.760 & 0.468 & 0.855 & 0.772 & 0.293 & 0.748 & 0.734 & 6.5 & 0.983 & 0.882 & 0.984 & 0.835 & 0.851 & 0.920 & \underline{0.901} & 0.818 & 0.656 & 0.474 & 0.810 & 0.768 & 7.9 & 0.750 & 7.1 \\
\dotNatural Med-SA & 15.0 M & 0.877 & 0.798 & 0.529 & 0.125 & 0.358 & 0.470 & 0.442 & 0.704 & 0.285 & 0.371 & 0.506 & 0.000 & 0.442 & 0.445 & 12.5 & 0.931 & 0.652 & 0.915 & 0.000 & 0.000 & 0.671 & 0.760 & 0.708 & 0.581 & 0.442 & 0.830 & 0.626 & 11.6 & 0.527 & 12.1 \\
\dotNatural 3DSAM-adapter & 22.3 M & 0.445 & 0.367 & 0.162 & 0.088 & 0.019 & 0.325 & 0.276 & 0.499 & 0.075 & 0.161 & 0.215 & 0.067 & 0.268 & 0.239 & 14.0 & 0.387 & 0.672 & 0.578 & 0.672 & 0.671 & 0.447 & 0.491 & 0.337 & 0.025 & 0.000 & 0.042 & 0.258 & 13.8 & 0.248 & 13.9 \\
\dotNatural SegDINO & 3.7 M & 0.905 & 0.812 & 0.631 & 0.243 & 0.350 & 0.592 & 0.554 & \textbf{0.827} & 0.342 & 0.576 & 0.467 & 0.130 & 0.409 & 0.540 & 9.8 & 0.957 & 0.722 & 0.956 & 0.662 & 0.694 & 0.872 & 0.855 & 0.744 & 0.690 & 0.542 & 0.770 & 0.738 & 10.8 & 0.630 & 10.3 \\
\dotMedCT STU-Net & 58.2 M & 0.973 & \textbf{0.956} & \underline{0.924} & \underline{0.801} & 0.815 & \underline{0.898} & 0.867 & 0.784 & 0.502 & 0.859 & \underline{0.805} & 0.294 & 0.760 & 0.757 & \underline{3.2} & \underline{0.984} & 0.885 & \textbf{0.987} & \underline{0.843} & \textbf{0.862} & 0.921 & \underline{0.901} & 0.871 & 0.750 & 0.637 & 0.873 & 0.829 & 5.4 & 0.790 & 4.2 \\
\dotMedCT VoCo & 30.7 M & \underline{0.974} & \underline{0.955} & 0.908 & 0.783 & 0.831 & 0.895 & 0.866 & 0.781 & 0.482 & \textbf{0.862} & 0.777 & 0.215 & 0.756 & 0.746 & 4.5 & 0.983 & 0.885 & \underline{0.986} & 0.840 & \underline{0.861} & 0.920 & \underline{0.901} & 0.898 & \underline{0.817} & 0.671 & 0.885 & \underline{0.847} & \underline{3.7} & \underline{0.792} & \underline{4.1} \\
\dotMedCT VISTA3D & 217.6 M & 0.962 & 0.944 & \textbf{0.926} & \textbf{0.841} & 0.821 & 0.803 & 0.789 & 0.591 & 0.421 & 0.850 & 0.772 & \textbf{0.402} & \underline{0.774} & 0.701 & 6.7 & 0.967 & 0.788 & 0.974 & 0.716 & 0.683 & \textbf{0.937} & \textbf{0.921} & 0.878 & 0.775 & \textbf{0.724} & 0.871 & 0.835 & 5.4 & 0.762 & 6.1 \\
\dotMedCT Swin UNETR & 63.1 M & 0.850 & 0.805 & 0.582 & 0.465 & 0.575 & 0.599 & 0.611 & 0.725 & 0.146 & 0.718 & 0.490 & 0.217 & 0.418 & 0.537 & 11.2 & 0.967 & 0.849 & 0.968 & 0.763 & 0.793 & 0.874 & 0.870 & 0.589 & 0.305 & 0.156 & 0.731 & 0.615 & 11.8 & 0.573 & 11.5 \\
\dotMedMRI MARS & 73.7 M & 0.660 & 0.811 & 0.782 & 0.498 & 0.622 & 0.803 & 0.747 & 0.728 & 0.152 & 0.713 & 0.651 & 0.120 & 0.598 & 0.583 & 10.5 & 0.963 & 0.860 & 0.970 & 0.778 & 0.810 & 0.887 & 0.883 & 0.680 & 0.461 & 0.295 & 0.729 & 0.671 & 10.8 & 0.623 & 10.6 \\
\dotMedBoth 3DINO & 43.0 M & 0.969 & 0.944 & 0.870 & 0.690 & 0.797 & 0.837 & 0.800 & 0.733 & 0.495 & \underline{0.860} & 0.728 & \underline{0.365} & 0.727 & 0.728 & 6.0 & 0.983 & 0.869 & 0.984 & 0.794 & 0.828 & 0.915 & 0.895 & 0.866 & 0.780 & 0.687 & 0.876 & 0.837 & 6.2 & 0.777 & 6.1 \\
\midrule \dotMedCT SNIP (MedDINOv3) & 5.0 M & 0.968 & 0.954 & 0.901 & 0.759 & \underline{0.859} & 0.891 & 0.857 & \underline{0.820} & \textbf{0.562} & 0.837 & 0.794 & 0.254 & 0.745 & \textbf{0.763} & 4.7 & \textbf{0.985} & 0.881 & \underline{0.986} & 0.836 & 0.851 & 0.865 & 0.883 & 0.894 & 0.802 & 0.685 & 0.884 & 0.840 & 5.6 & \textbf{0.798} & 5.1 \\
\dotNatural SNIP (DINOv3) & 5.0 M & 0.970 & 0.950 & 0.886 & 0.717 & 0.832 & 0.890 & 0.861 & 0.746 & \underline{0.550} & 0.814 & 0.777 & 0.197 & 0.736 & 0.738 & 6.5 & \underline{0.984} & 0.878 & 0.985 & 0.832 & 0.850 & 0.882 & 0.881 & \textbf{0.914} & \textbf{0.830} & \underline{0.702} & \textbf{0.888} & \textbf{0.850} & 4.0 & 0.789 & 5.4 \\
\dotNatural SNIP (V-JEPA) & 5.0 M & \textbf{0.975} & \textbf{0.956} & 0.910 & 0.781 & \textbf{0.861} & 0.896 & \textbf{0.873} & 0.790 & 0.528 & 0.856 & \textbf{0.807} & 0.245 & \textbf{0.785} & \underline{0.761} & \textbf{2.8} & \textbf{0.985} & \textbf{0.888} & \textbf{0.987} & \textbf{0.844} & \textbf{0.862} & \underline{0.923} & \underline{0.901} & \underline{0.911} & 0.790 & 0.653 & \underline{0.886} & 0.843 & \textbf{2.9} & \textbf{0.798} & \textbf{2.9} \\
\bottomrule
\end{tabular}
}
\label{tab:main}
\end{table*}

%% file: tables/main-nsd.tex
\begin{table*}[tp]
\centering
\caption{\textbf{$20$-shot comparison of SNIP with competing baselines using Normalized Surface Dice.} Columns report NSD (tolerance $\tau{=}3$\,mm) for each target, together with dataset level averages, overall average NSD, and average rank. ``Train. Param.'' is the number of trainable parameters. Bold and underlined values indicate the best and second best results, respectively. Higher NSD and lower rank indicate better performance. Predictions are identical to those in Table~\ref{tab:main}; only the metric differs. Color dots mark the method category: \dotScratch 3D from-scratch, \dotNatural 2D natural image/video foundation model, \dotMedCT 3D medical foundation model (CT-pretrained), \dotMedMRI 3D medical foundation model (MRI-pretrained), and \dotMedBoth 3D medical foundation model (CT$+$MRI-pretrained).}
\setlength{\tabcolsep}{2pt}
\resizebox{\textwidth}{!}{%
\begin{tabular}{l c ccccccccccccc cc ccccccccccc cc cc}
\toprule
\makecell[l]{Method\\(20-shot)} & \makecell{Train.\\Param.} & \multicolumn{13}{c}{CT / CBCT} & \multicolumn{2}{c}{CT/CBCT Ave.} & \multicolumn{11}{c}{MRI} & \multicolumn{2}{c}{MRI Ave.} & \multicolumn{2}{c}{Overall} \\
\cmidrule(lr){3-15} \cmidrule(lr){16-17} \cmidrule(lr){18-28} \cmidrule(lr){29-30} \cmidrule(lr){31-32}
& & \multicolumn{5}{c}{D1} & \multicolumn{2}{c}{D2} & \multicolumn{1}{c}{D3} & \multicolumn{1}{c}{D4} & \multicolumn{1}{c}{D5} & \multicolumn{3}{c}{D6} & & & \multicolumn{5}{c}{D8} & \multicolumn{2}{c}{D9} & \multicolumn{2}{c}{D10} & \multicolumn{1}{c}{D11} & \multicolumn{1}{c}{D12} & & & & \\
\cmidrule(lr){3-7} \cmidrule(lr){8-9} \cmidrule(lr){10-10} \cmidrule(lr){11-11} \cmidrule(lr){12-12} \cmidrule(lr){13-15} \cmidrule(lr){18-22} \cmidrule(lr){23-24} \cmidrule(lr){25-26} \cmidrule(lr){27-27} \cmidrule(lr){28-28}
& & Liv & Spl & Sto & Pan & Gall & Art & Vein & Bone & Lip & Oral & LgB & Sig & SmB & NSD & Rank & Fem & FemC & Tib & TibC & Pat & FHL & FHR & Bla & Rec & Anu & Myo & NSD & Rank & NSD & Rank \\
\midrule \dotScratch nnU-Net & 30.7 M & 0.958 & 0.975 & 0.881 & 0.781 & 0.890 & \textbf{0.964} & \underline{0.939} & 0.718 & 0.568 & 0.719 & 0.773 & 0.248 & 0.769 & 0.742 & 6.0 & 0.996 & \textbf{0.996} & 0.994 & \underline{0.994} & 0.993 & 0.909 & 0.893 & 0.877 & 0.767 & 0.629 & \underline{0.855} & 0.840 & 5.7 & 0.787 & 5.9 \\
\dotScratch MedNeXt & 17.6 M & 0.937 & 0.954 & 0.887 & 0.778 & 0.720 & 0.958 & 0.931 & 0.719 & 0.590 & 0.736 & 0.777 & 0.356 & 0.778 & 0.747 & 6.3 & 0.994 & \underline{0.995} & 0.992 & 0.988 & 0.986 & 0.909 & \underline{0.898} & 0.784 & 0.628 & 0.475 & 0.702 & 0.755 & 8.0 & 0.751 & 7.1 \\
\dotNatural Med-SA & 15.0 M & 0.635 & 0.708 & 0.321 & 0.132 & 0.379 & 0.658 & 0.639 & 0.569 & 0.367 & 0.252 & 0.451 & 0.000 & 0.402 & 0.426 & 12.3 & 0.818 & 0.857 & 0.837 & 0.014 & 0.001 & 0.482 & 0.590 & 0.619 & 0.524 & 0.402 & 0.763 & 0.556 & 11.6 & 0.485 & 12.0 \\
\dotNatural 3DSAM-adapter & 22.3 M & 0.266 & 0.258 & 0.100 & 0.087 & 0.022 & 0.415 & 0.394 & 0.427 & 0.098 & 0.083 & 0.171 & 0.080 & 0.228 & 0.220 & 14.0 & 0.220 & 0.783 & 0.330 & 0.818 & 0.769 & 0.311 & 0.351 & 0.249 & 0.038 & 0.001 & 0.052 & 0.222 & 13.8 & 0.221 & 13.9 \\
\dotNatural SegDINO & 3.7 M & 0.690 & 0.658 & 0.425 & 0.269 & 0.360 & 0.606 & 0.587 & \textbf{0.830} & 0.513 & 0.431 & 0.385 & 0.162 & 0.396 & 0.528 & 9.8 & 0.953 & 0.980 & 0.940 & 0.969 & 0.970 & 0.794 & 0.774 & 0.656 & 0.642 & 0.570 & 0.692 & 0.731 & 10.4 & 0.620 & 10.1 \\
\dotMedCT STU-Net & 58.2 M & \underline{0.961} & 0.975 & \underline{0.909} & \underline{0.819} & 0.866 & \underline{0.962} & \underline{0.939} & 0.746 & 0.648 & 0.740 & \underline{0.804} & 0.338 & 0.788 & 0.772 & \underline{3.4} & 0.998 & \textbf{0.996} & \textbf{0.999} & \underline{0.994} & \underline{0.994} & 0.911 & 0.895 & 0.849 & 0.732 & 0.647 & 0.828 & 0.833 & 5.5 & 0.800 & 4.4 \\
\dotMedCT VoCo & 30.7 M & \underline{0.961} & 0.974 & 0.891 & 0.798 & 0.885 & 0.961 & \underline{0.939} & 0.743 & 0.625 & \textbf{0.747} & 0.778 & 0.288 & 0.784 & 0.764 & 4.3 & 0.996 & \textbf{0.996} & 0.997 & 0.993 & \textbf{0.995} & 0.908 & 0.896 & 0.885 & \underline{0.794} & 0.676 & 0.852 & \underline{0.853} & 4.3 & 0.804 & \underline{4.3} \\
\dotMedCT VISTA3D & 217.6 M & 0.934 & 0.960 & \textbf{0.919} & \textbf{0.871} & 0.850 & 0.885 & 0.867 & 0.583 & 0.519 & 0.718 & 0.777 & \textbf{0.474} & \underline{0.794} & 0.714 & 6.5 & 0.976 & 0.953 & 0.988 & 0.957 & 0.888 & \textbf{0.929} & \textbf{0.899} & 0.854 & 0.733 & \textbf{0.710} & 0.794 & 0.833 & 5.6 & 0.768 & 6.1 \\
\dotMedCT Swin UNETR & 63.1 M & 0.638 & 0.690 & 0.427 & 0.437 & 0.545 & 0.480 & 0.564 & 0.630 & 0.248 & 0.566 & 0.458 & 0.267 & 0.440 & 0.484 & 11.7 & 0.900 & 0.987 & 0.954 & 0.967 & 0.974 & 0.836 & 0.845 & 0.574 & 0.315 & 0.186 & 0.653 & 0.616 & 12.2 & 0.544 & 11.9 \\
\dotMedMRI MARS & 73.7 M & 0.481 & 0.690 & 0.710 & 0.488 & 0.596 & 0.821 & 0.774 & 0.668 & 0.258 & 0.571 & 0.601 & 0.128 & 0.560 & 0.553 & 10.2 & 0.913 & \underline{0.995} & 0.952 & 0.981 & 0.985 & 0.843 & 0.858 & 0.641 & 0.452 & 0.309 & 0.654 & 0.665 & 11.0 & 0.604 & 10.5 \\
\dotMedBoth 3DINO & 43.0 M & 0.942 & 0.950 & 0.829 & 0.694 & 0.845 & 0.874 & 0.822 & 0.654 & 0.637 & 0.740 & 0.729 & \underline{0.440} & 0.744 & 0.728 & 6.8 & 0.998 & \textbf{0.996} & \underline{0.998} & \textbf{0.995} & \underline{0.994} & 0.898 & 0.877 & 0.833 & 0.739 & 0.681 & 0.807 & 0.832 & 5.8 & 0.775 & 6.3 \\
\midrule \dotMedCT SNIP (MedDINOv3) & 5.0 M & 0.939 & \underline{0.976} & 0.876 & 0.768 & \underline{0.912} & 0.959 & 0.936 & \underline{0.795} & \textbf{0.697} & 0.698 & 0.777 & 0.276 & 0.764 & \underline{0.773} & 5.0 & \textbf{1.000} & \textbf{0.996} & \textbf{0.999} & \textbf{0.995} & 0.993 & 0.858 & 0.875 & 0.873 & 0.776 & 0.681 & 0.852 & 0.844 & 4.5 & \underline{0.805} & 4.8 \\
\dotNatural SNIP (DINOv3) & 5.0 M & 0.946 & 0.963 & 0.856 & 0.727 & 0.878 & 0.958 & 0.938 & 0.714 & \underline{0.687} & 0.673 & 0.771 & 0.205 & 0.759 & 0.746 & 6.7 & 0.997 & \textbf{0.996} & 0.996 & 0.993 & 0.993 & 0.870 & 0.868 & \underline{0.899} & \textbf{0.807} & \underline{0.698} & \textbf{0.862} & \textbf{0.855} & \underline{3.6} & 0.796 & 5.3 \\
\dotNatural SNIP (V-JEPA) & 5.0 M & \textbf{0.964} & \textbf{0.977} & 0.902 & 0.789 & \textbf{0.923} & \underline{0.962} & \textbf{0.944} & 0.754 & 0.658 & \underline{0.743} & \textbf{0.806} & 0.321 & \textbf{0.809} & \textbf{0.777} & \textbf{2.0} & \underline{0.999} & \textbf{0.996} & \textbf{0.999} & \underline{0.994} & \textbf{0.995} & \underline{0.918} & \textbf{0.899} & \textbf{0.901} & 0.768 & 0.653 & \underline{0.855} & 0.850 & \textbf{3.0} & \textbf{0.810} & \textbf{2.5} \\
\bottomrule
\end{tabular}
}
\label{tab:main-nsd}
\end{table*}

%% file: tables/main-5shot.tex
\begin{table*}[tp]
\centering
\caption{\textbf{$5$-shot comparison of SNIP with competing baselines.}
Columns report DSC for each target, together with dataset level averages,
overall average DSC, and average rank. ``Train. Param.'' is the number of
trainable parameters. Bold and underlined values indicate the best and second
best results, respectively. Higher DSC and lower rank indicate better
performance. Color dots mark the method category: \dotScratch 3D from-scratch,
\dotNatural 2D natural image/video foundation model, \dotMedCT 3D medical
foundation model (CT-pretrained), \dotMedMRI 3D medical foundation
model (MRI-pretrained), and \dotMedBoth 3D medical foundation model (CT$+$MRI-pretrained).}
\setlength{\tabcolsep}{2pt}
\resizebox{\textwidth}{!}{%
\begin{tabular}{l c ccccccccccccc cc ccccccccccc cc cc}
\toprule
\makecell[l]{Method\\(5-shot)} & \makecell{Train.\\Param.} & \multicolumn{13}{c}{CT / CBCT} & \multicolumn{2}{c}{CT/CBCT Ave.} & \multicolumn{11}{c}{MRI} & \multicolumn{2}{c}{MRI Ave.} & \multicolumn{2}{c}{Overall} \\
\cmidrule(lr){3-15} \cmidrule(lr){16-17} \cmidrule(lr){18-28} \cmidrule(lr){29-30} \cmidrule(lr){31-32}
& & \multicolumn{5}{c}{D1} & \multicolumn{2}{c}{D2} & \multicolumn{1}{c}{D3} & \multicolumn{1}{c}{D4} & \multicolumn{1}{c}{D5} & \multicolumn{3}{c}{D6} & & & \multicolumn{5}{c}{D8} & \multicolumn{2}{c}{D9} & \multicolumn{2}{c}{D10} & \multicolumn{1}{c}{D11} & \multicolumn{1}{c}{D12} & & & & \\
\cmidrule(lr){3-7} \cmidrule(lr){8-9} \cmidrule(lr){10-10} \cmidrule(lr){11-11} \cmidrule(lr){12-12} \cmidrule(lr){13-15} \cmidrule(lr){18-22} \cmidrule(lr){23-24} \cmidrule(lr){25-26} \cmidrule(lr){27-27} \cmidrule(lr){28-28}
& & Liv & Spl & Sto & Pan & Gall & Art & Vein & Bone & Lip & Oral & LgB & Sig & SmB & DSC & Rank & Fem & FemC & Tib & TibC & Pat & FHL & FHR & Bla & Rec & Anu & Myo & DSC & Rank & DSC & Rank \\
\midrule
\dotScratch nnU-Net & 30.7 M & 0.950 & 0.940 & 0.730 & 0.641 & 0.608 & \underline{0.888} & \underline{0.857} & 0.593 & 0.387 & 0.781 & 0.721 & 0.188 & 0.642 & 0.654 & 5.7 & \underline{0.978} & 0.874 & 0.978 & 0.796 & 0.799 & \underline{0.915} & 0.895 & 0.758 & 0.614 & 0.318 & 0.810 & 0.721 & 6.8 & 0.684 & 6.2 \\
\dotScratch MedNeXt & 17.6 M & 0.914 & 0.853 & 0.627 & 0.604 & 0.371 & 0.885 & \underline{0.857} & \underline{0.615} & 0.311 & 0.716 & 0.706 & 0.183 & 0.619 & 0.615 & 6.8 & 0.974 & 0.869 & 0.973 & 0.776 & 0.769 & 0.899 & 0.847 & 0.753 & 0.522 & 0.089 & 0.648 & 0.624 & 9.8 & 0.619 & 8.2 \\
\dotNatural Med-SA & 15.0 M & 0.886 & 0.629 & 0.221 & 0.126 & 0.445 & 0.463 & 0.467 & 0.520 & 0.216 & 0.362 & 0.447 & 0.087 & 0.431 & 0.391 & 12.0 & 0.857 & 0.346 & 0.875 & 0.001 & 0.000 & 0.797 & 0.816 & 0.657 & 0.578 & 0.437 & 0.723 & 0.600 & 10.2 & 0.486 & 11.2 \\
\dotNatural 3DSAM-adapter & 22.3 M & 0.554 & 0.163 & 0.119 & 0.117 & 0.058 & 0.265 & 0.298 & 0.339 & 0.052 & 0.039 & 0.000 & 0.000 & 0.000 & 0.152 & 14.0 & 0.361 & 0.670 & 0.572 & 0.666 & 0.733 & 0.207 & 0.000 & 0.336 & 0.081 & 0.000 & 0.204 & 0.223 & 13.8 & 0.185 & 13.9 \\
\dotNatural SegDINO & 3.7 M & 0.838 & 0.706 & 0.381 & 0.094 & 0.140 & 0.528 & 0.499 & 0.481 & 0.220 & 0.494 & 0.353 & 0.067 & 0.315 & 0.398 & 12.0 & 0.948 & 0.632 & 0.949 & 0.585 & 0.588 & 0.855 & 0.845 & 0.756 & 0.638 & 0.455 & 0.596 & 0.668 & 9.2 & 0.520 & 10.7 \\
\dotMedCT STU-Net & 58.2 M & \underline{0.965} & \underline{0.947} & 0.860 & 0.768 & 0.635 & \textbf{0.889} & \underline{0.857} & 0.555 & 0.421 & 0.764 & \textbf{0.768} & 0.183 & 0.706 & 0.667 & 4.3 & \underline{0.978} & 0.871 & \textbf{0.985} & 0.806 & 0.817 & 0.914 & \underline{0.907} & 0.739 & 0.638 & 0.395 & 0.811 & 0.739 & 5.4 & 0.700 & 4.8 \\
\dotMedCT VoCo & 30.7 M & 0.960 & \textbf{0.949} & 0.766 & 0.737 & 0.659 & \textbf{0.889} & \textbf{0.861} & 0.573 & 0.393 & 0.787 & \underline{0.744} & 0.175 & 0.693 & 0.663 & 4.8 & 0.967 & \underline{0.875} & 0.975 & 0.792 & 0.793 & \underline{0.915} & 0.893 & 0.810 & 0.623 & 0.428 & 0.812 & 0.748 & 5.4 & 0.702 & 5.1 \\
\dotMedCT VISTA3D & 217.6 M & 0.946 & 0.931 & \textbf{0.915} & \textbf{0.831} & \textbf{0.805} & 0.694 & 0.698 & \textbf{0.633} & 0.300 & 0.720 & 0.712 & \textbf{0.342} & \underline{0.712} & 0.637 & 5.0 & 0.911 & 0.596 & 0.958 & 0.616 & 0.653 & \textbf{0.917} & \textbf{0.913} & 0.803 & \textbf{0.674} & \textbf{0.595} & 0.685 & 0.736 & 4.8 & 0.682 & 4.9 \\
\dotMedCT Swin UNETR & 63.1 M & 0.781 & 0.649 & 0.412 & 0.270 & 0.393 & 0.599 & 0.535 & 0.545 & 0.061 & 0.623 & 0.278 & 0.124 & 0.256 & 0.419 & 11.2 & 0.951 & 0.832 & 0.925 & 0.647 & 0.699 & 0.848 & 0.837 & 0.588 & 0.179 & 0.024 & 0.591 & 0.530 & 12.0 & 0.470 & 11.5 \\
\dotMedMRI MARS & 73.7 M & 0.730 & 0.678 & 0.569 & 0.320 & 0.475 & 0.686 & 0.559 & 0.530 & 0.110 & 0.614 & 0.566 & 0.086 & 0.512 & 0.470 & 10.7 & 0.956 & 0.843 & 0.947 & 0.686 & 0.700 & 0.890 & 0.871 & 0.606 & 0.317 & 0.016 & 0.616 & 0.560 & 10.8 & 0.511 & 10.7 \\
\dotMedBoth 3DINO & 43.0 M & 0.949 & 0.897 & 0.641 & 0.524 & 0.608 & 0.832 & 0.801 & 0.578 & 0.418 & \textbf{0.819} & 0.644 & 0.323 & 0.678 & 0.651 & 5.3 & \underline{0.978} & 0.844 & 0.979 & 0.782 & 0.809 & 0.898 & 0.879 & 0.806 & \underline{0.667} & \underline{0.571} & 0.829 & \textbf{0.781} & 4.8 & 0.710 & 5.1 \\
\midrule
\dotMedCT SNIP (MedDINOv3) & 5.0 M & 0.964 & 0.939 & \underline{0.889} & \underline{0.773} & 0.774 & 0.877 & 0.845 & 0.541 & \textbf{0.520} & 0.803 & 0.740 & \underline{0.340} & 0.710 & \textbf{0.698} & \underline{4.0} & \textbf{0.984} & 0.871 & \underline{0.984} & \underline{0.810} & \underline{0.819} & 0.911 & 0.891 & 0.786 & 0.618 & 0.355 & 0.841 & 0.739 & 5.4 & \underline{0.717} & \underline{4.6} \\
\dotNatural SNIP (DINOv3) & 5.0 M & 0.959 & 0.931 & 0.756 & 0.646 & 0.720 & 0.879 & 0.850 & 0.571 & \underline{0.477} & 0.747 & 0.694 & 0.276 & 0.684 & 0.669 & 5.3 & \textbf{0.984} & 0.874 & \textbf{0.985} & \underline{0.810} & 0.818 & 0.910 & 0.895 & \textbf{0.837} & 0.660 & 0.130 & \textbf{0.855} & 0.706 & \underline{4.0} & 0.686 & 4.7 \\
\dotNatural SNIP (V-JEPA) & 5.0 M & \textbf{0.968} & \textbf{0.949} & 0.739 & 0.712 & \underline{0.802} & 0.882 & 0.856 & 0.609 & 0.475 & \underline{0.807} & 0.739 & 0.163 & \textbf{0.732} & \underline{0.690} & \textbf{3.8} & \textbf{0.984} & \textbf{0.878} & \textbf{0.985} & \textbf{0.815} & \textbf{0.826} & \underline{0.915} & 0.904 & \underline{0.836} & 0.600 & 0.492 & \underline{0.847} & \underline{0.773} & \textbf{2.6} & \textbf{0.728} & \textbf{3.3} \\
\bottomrule
\end{tabular}
}
\label{tab:main-5shot}
\end{table*}

%% file: tables/main-nsd-5shot.tex
\begin{table*}[tp]
\centering
\caption{\textbf{$5$-shot comparison of SNIP with competing baselines using Normalized Surface Dice.} Columns report NSD (tolerance $\tau{=}3$\,mm) for each target, together with dataset level averages, overall average NSD, and average rank. ``Train. Param.'' is the number of trainable parameters. Bold and underlined values indicate the best and second best results, respectively. Higher NSD and lower rank indicate better performance. Predictions are identical to those in Table~\ref{tab:main-5shot}; only the metric differs. Color dots mark the method category: \dotScratch 3D from-scratch, \dotNatural 2D natural image/video foundation model, \dotMedCT 3D medical foundation model (CT-pretrained), \dotMedMRI 3D medical foundation model (MRI-pretrained), and \dotMedBoth 3D medical foundation model (CT$+$MRI-pretrained).}
\setlength{\tabcolsep}{2pt}
\resizebox{\textwidth}{!}{%
\begin{tabular}{l c ccccccccccccc cc ccccccccccc cc cc}
\toprule
\makecell[l]{Method\\(5-shot)} & \makecell{Train.\\Param.} & \multicolumn{13}{c}{CT / CBCT} & \multicolumn{2}{c}{CT/CBCT Ave.} & \multicolumn{11}{c}{MRI} & \multicolumn{2}{c}{MRI Ave.} & \multicolumn{2}{c}{Overall} \\
\cmidrule(lr){3-15} \cmidrule(lr){16-17} \cmidrule(lr){18-28} \cmidrule(lr){29-30} \cmidrule(lr){31-32}
& & \multicolumn{5}{c}{D1} & \multicolumn{2}{c}{D2} & \multicolumn{1}{c}{D3} & \multicolumn{1}{c}{D4} & \multicolumn{1}{c}{D5} & \multicolumn{3}{c}{D6} & & & \multicolumn{5}{c}{D8} & \multicolumn{2}{c}{D9} & \multicolumn{2}{c}{D10} & \multicolumn{1}{c}{D11} & \multicolumn{1}{c}{D12} & & & & \\
\cmidrule(lr){3-7} \cmidrule(lr){8-9} \cmidrule(lr){10-10} \cmidrule(lr){11-11} \cmidrule(lr){12-12} \cmidrule(lr){13-15} \cmidrule(lr){18-22} \cmidrule(lr){23-24} \cmidrule(lr){25-26} \cmidrule(lr){27-27} \cmidrule(lr){28-28}
& & Liv & Spl & Sto & Pan & Gall & Art & Vein & Bone & Lip & Oral & LgB & Sig & SmB & NSD & Rank & Fem & FemC & Tib & TibC & Pat & FHL & FHR & Bla & Rec & Anu & Myo & NSD & Rank & NSD & Rank \\
\midrule
\dotScratch nnU-Net & 30.7 M & 0.915 & 0.950 & 0.704 & 0.661 & 0.658 & \underline{0.951} & 0.928 & 0.587 & 0.523 & 0.609 & 0.703 & 0.228 & 0.660 & 0.661 & 5.8 & 0.987 & \underline{0.992} & 0.988 & 0.961 & 0.937 & \underline{0.905} & 0.890 & 0.751 & 0.579 & 0.312 & 0.730 & 0.716 & 6.5 & 0.686 & 6.1 \\
\dotScratch MedNeXt & 17.6 M & 0.847 & 0.845 & 0.560 & 0.594 & 0.422 & \underline{0.951} & \underline{0.932} & 0.597 & 0.425 & 0.557 & 0.692 & 0.211 & 0.640 & 0.615 & 6.7 & 0.973 & 0.988 & 0.979 & 0.949 & 0.916 & 0.882 & 0.831 & 0.709 & 0.489 & 0.096 & 0.589 & 0.620 & 9.8 & 0.617 & 8.1 \\
\dotNatural Med-SA & 15.0 M & 0.651 & 0.463 & 0.218 & 0.137 & 0.434 & 0.636 & 0.630 & 0.507 & 0.297 & 0.235 & 0.434 & 0.150 & 0.383 & 0.396 & 11.5 & 0.736 & 0.548 & 0.668 & 0.013 & 0.010 & 0.698 & 0.718 & 0.575 & 0.508 & 0.470 & 0.688 & 0.560 & 10.0 & 0.471 & 10.8 \\
\dotNatural 3DSAM-adapter & 22.3 M & 0.313 & 0.158 & 0.073 & 0.108 & 0.074 & 0.328 & 0.359 & 0.234 & 0.068 & 0.021 & 0.000 & 0.000 & 0.000 & 0.135 & 14.0 & 0.202 & 0.813 & 0.295 & 0.929 & 0.930 & 0.068 & 0.000 & 0.234 & 0.073 & 0.000 & 0.199 & 0.204 & 13.8 & 0.167 & 13.9 \\
\dotNatural SegDINO & 3.7 M & 0.527 & 0.475 & 0.268 & 0.132 & 0.164 & 0.527 & 0.522 & 0.506 & 0.364 & 0.339 & 0.309 & 0.103 & 0.333 & 0.383 & 12.2 & 0.922 & 0.955 & 0.935 & 0.925 & 0.928 & 0.736 & 0.735 & 0.645 & 0.566 & 0.459 & 0.550 & 0.657 & 9.6 & 0.507 & 11.0 \\
\dotMedCT STU-Net & 58.2 M & \underline{0.935} & \underline{0.961} & 0.816 & \underline{0.793} & 0.696 & \textbf{0.955} & \textbf{0.933} & 0.561 & 0.571 & 0.592 & \textbf{0.761} & 0.243 & \underline{0.734} & 0.681 & 4.4 & 0.978 & 0.990 & 0.996 & 0.974 & 0.955 & 0.902 & \textbf{0.898} & 0.726 & 0.604 & 0.401 & 0.744 & 0.738 & 5.3 & 0.707 & 4.8 \\
\dotMedCT VoCo & 30.7 M & 0.918 & \textbf{0.965} & 0.729 & 0.750 & 0.708 & \textbf{0.955} & \textbf{0.933} & 0.574 & 0.523 & 0.627 & \underline{0.737} & 0.237 & 0.711 & 0.674 & 4.5 & 0.965 & \underline{0.992} & 0.977 & 0.957 & 0.941 & 0.902 & 0.884 & 0.789 & 0.590 & 0.440 & 0.731 & 0.744 & 5.2 & 0.706 & 4.8 \\
\dotMedCT VISTA3D & 217.6 M & 0.887 & 0.933 & \textbf{0.887} & \textbf{0.856} & \underline{0.820} & 0.719 & 0.739 & \textbf{0.609} & 0.402 & 0.523 & 0.732 & \textbf{0.414} & 0.733 & 0.628 & 5.0 & 0.921 & 0.808 & 0.953 & 0.877 & 0.868 & 0.884 & 0.887 & 0.759 & \underline{0.617} & \underline{0.548} & 0.635 & 0.728 & 7.0 & 0.673 & 5.9 \\
\dotMedCT Swin UNETR & 63.1 M & 0.497 & 0.626 & 0.286 & 0.240 & 0.384 & 0.532 & 0.565 & 0.536 & 0.133 & 0.443 & 0.252 & 0.190 & 0.280 & 0.385 & 11.7 & 0.897 & 0.983 & 0.888 & 0.928 & 0.919 & 0.822 & 0.807 & 0.544 & 0.189 & 0.045 & 0.586 & 0.547 & 11.6 & 0.458 & 11.6 \\
\dotMedMRI MARS & 73.7 M & 0.491 & 0.663 & 0.459 & 0.284 & 0.498 & 0.634 & 0.554 & 0.532 & 0.208 & 0.462 & 0.530 & 0.102 & 0.509 & 0.443 & 10.7 & 0.887 & 0.987 & 0.882 & 0.924 & 0.928 & 0.874 & 0.857 & 0.556 & 0.312 & 0.028 & 0.588 & 0.567 & 11.0 & 0.499 & 10.8 \\
\dotMedBoth 3DINO & 43.0 M & 0.888 & 0.870 & 0.595 & 0.517 & 0.654 & 0.861 & 0.844 & 0.564 & 0.572 & \underline{0.654} & 0.625 & 0.352 & 0.690 & 0.650 & 5.8 & 0.994 & 0.989 & 0.994 & \textbf{0.992} & \textbf{0.989} & 0.867 & 0.848 & 0.772 & 0.605 & \textbf{0.569} & 0.758 & \underline{0.773} & \underline{3.8} & 0.706 & 4.9 \\
\midrule
\dotMedCT SNIP (MedDINOv3) & 5.0 M & 0.925 & 0.940 & \underline{0.848} & 0.766 & 0.812 & 0.947 & 0.923 & 0.552 & \textbf{0.654} & 0.648 & 0.705 & \underline{0.386} & 0.717 & \textbf{0.708} & \underline{4.0} & 0.996 & \textbf{0.994} & 0.995 & \underline{0.984} & \underline{0.980} & 0.902 & 0.883 & 0.763 & 0.582 & 0.374 & 0.787 & 0.743 & 5.0 & \underline{0.724} & \underline{4.5} \\
\dotNatural SNIP (DINOv3) & 5.0 M & 0.909 & 0.929 & 0.716 & 0.631 & 0.756 & 0.947 & 0.927 & 0.576 & 0.610 & 0.571 & 0.671 & 0.310 & 0.693 & 0.673 & 5.2 & \underline{0.997} & \textbf{0.994} & \textbf{0.999} & \underline{0.984} & 0.975 & 0.900 & 0.885 & \underline{0.805} & \textbf{0.622} & 0.137 & \underline{0.815} & 0.710 & 4.2 & 0.690 & 4.7 \\
\dotNatural SNIP (V-JEPA) & 5.0 M & \textbf{0.942} & \textbf{0.965} & 0.714 & 0.714 & \textbf{0.856} & 0.946 & 0.927 & \underline{0.606} & \underline{0.613} & \textbf{0.663} & 0.734 & 0.184 & \textbf{0.744} & \underline{0.702} & \textbf{3.7} & \textbf{0.998} & \textbf{0.994} & \underline{0.998} & 0.979 & 0.969 & \textbf{0.907} & \underline{0.895} & \textbf{0.815} & 0.577 & 0.510 & \textbf{0.816} & \textbf{0.782} & \textbf{2.2} & \textbf{0.738} & \textbf{3.0} \\
\bottomrule
\end{tabular}
}
\label{tab:main-nsd-5shot}
\end{table*}

%% file: tables/main-full.tex
\begin{table*}[t]
\centering
\caption{\textbf{Full data comparison of SNIP with competing baselines.} Columns report DSC for each target, together with dataset level averages, overall average DSC, and average rank. ``Train. Param.'' is the number of trainable parameters. Bold and underlined values indicate the best and second best results, respectively. Higher DSC and lower rank indicate better performance.}
\setlength{\tabcolsep}{2pt}
\resizebox{\textwidth}{!}{%
\begin{tabular}{l c ccccccccccccc cc ccccccccccc cc cc}
\toprule
Method & \makecell{Train.\\Param.} & \multicolumn{13}{c}{CT / CBCT} & \multicolumn{2}{c}{CT/CBCT Ave.} & \multicolumn{11}{c}{MRI} & \multicolumn{2}{c}{MRI Ave.} & \multicolumn{2}{c}{Overall} \\
\cmidrule(lr){3-15} \cmidrule(lr){16-17} \cmidrule(lr){18-28} \cmidrule(lr){29-30} \cmidrule(lr){31-32}
& & \multicolumn{5}{c}{D1} & \multicolumn{2}{c}{D2} & \multicolumn{1}{c}{D3} & \multicolumn{1}{c}{D4} & \multicolumn{1}{c}{D5} & \multicolumn{3}{c}{D6} & & & \multicolumn{5}{c}{D8} & \multicolumn{2}{c}{D9} & \multicolumn{2}{c}{D10} & \multicolumn{1}{c}{D11} & \multicolumn{1}{c}{D12} & & & & \\
\cmidrule(lr){3-7} \cmidrule(lr){8-9} \cmidrule(lr){10-10} \cmidrule(lr){11-11} \cmidrule(lr){12-12} \cmidrule(lr){13-15} \cmidrule(lr){18-22} \cmidrule(lr){23-24} \cmidrule(lr){25-26} \cmidrule(lr){27-27} \cmidrule(lr){28-28}
& & Liv & Spl & Sto & Pan & Gall & Art & Vein & Bone & Lip & Oral & LgB & Sig & SmB & DSC & Rank & Fem & FemC & Tib & TibC & Pat & FHL & FHR & Bla & Rec & Anu & Myo & DSC & Rank & DSC & Rank \\
\midrule \dotScratch nnU-Net & 30.7 M & 0.975 & \underline{0.958} & \underline{0.939} & 0.829 & 0.855 & \textbf{0.908} & \underline{0.885} & 0.872 & 0.590 & \textbf{0.886} & 0.876 & 0.555 & 0.839 & 0.819 & 4.5 & \underline{0.985} & 0.895 & \underline{0.987} & 0.859 & 0.875 & 0.919 & 0.922 & \underline{0.945} & 0.885 & \underline{0.780} & \textbf{0.898} & \underline{0.887} & 3.3 & 0.850 & 4.0 \\
\dotScratch MedNeXt & 17.6 M & 0.974 & 0.957 & 0.931 & 0.825 & 0.835 & 0.905 & 0.884 & 0.853 & 0.606 & 0.877 & \underline{0.877} & \underline{0.583} & \underline{0.848} & 0.817 & 6.1 & 0.982 & 0.893 & \underline{0.987} & 0.859 & 0.873 & 0.926 & 0.927 & 0.938 & 0.835 & 0.747 & 0.865 & 0.869 & 7.5 & 0.841 & 6.7 \\
\dotNatural Med-SA & 15.0 M & 0.948 & 0.926 & 0.727 & 0.469 & 0.597 & 0.640 & 0.615 & 0.810 & 0.299 & 0.617 & 0.601 & 0.303 & 0.524 & 0.594 & 13.0 & 0.960 & 0.750 & 0.955 & 0.371 & 0.564 & 0.855 & 0.873 & 0.813 & 0.686 & 0.583 & 0.861 & 0.755 & 12.4 & 0.667 & 12.7 \\
\dotNatural 3DSAM-adapter & 22.3 M & 0.698 & 0.540 & 0.293 & 0.115 & 0.178 & 0.504 & 0.457 & 0.587 & 0.225 & 0.465 & 0.460 & 0.067 & 0.421 & 0.406 & 14.0 & 0.541 & 0.819 & 0.754 & 0.774 & 0.812 & 0.708 & 0.764 & 0.448 & 0.035 & 0.001 & 0.008 & 0.345 & 13.8 & 0.379 & 13.9 \\
\dotNatural SegDINO & 3.7 M & 0.941 & 0.894 & 0.817 & 0.567 & 0.587 & 0.692 & 0.664 & \underline{0.921} & 0.461 & 0.800 & 0.663 & 0.294 & 0.603 & 0.690 & 9.7 & 0.970 & 0.823 & 0.974 & 0.774 & 0.789 & 0.917 & 0.909 & 0.885 & 0.829 & 0.706 & 0.838 & 0.836 & 10.6 & 0.756 & 10.1 \\
\dotMedCT STU-Net & 58.2 M & \underline{0.976} & \textbf{0.959} & \underline{0.939} & 0.832 & \underline{0.879} & \underline{0.906} & 0.884 & 0.914 & 0.607 & 0.878 & \textbf{0.884} & 0.447 & 0.845 & 0.823 & 4.0 & \textbf{0.986} & \underline{0.902} & \textbf{0.988} & \underline{0.863} & \underline{0.880} & 0.919 & 0.912 & 0.943 & \underline{0.890} & \textbf{0.781} & \textbf{0.898} & \underline{0.887} & \underline{3.2} & 0.852 & \underline{3.6} \\
\dotMedCT VoCo & 30.7 M & 0.975 & \textbf{0.959} & 0.937 & 0.833 & 0.872 & \textbf{0.908} & \textbf{0.886} & 0.865 & 0.611 & \underline{0.880} & 0.876 & 0.502 & 0.840 & 0.818 & \underline{3.8} & 0.984 & 0.896 & \underline{0.987} & 0.859 & 0.875 & \underline{0.927} & \underline{0.928} & 0.944 & 0.885 & 0.773 & \underline{0.897} & 0.886 & 4.1 & 0.849 & 3.9 \\
\dotMedCT VISTA3D & 217.6 M & 0.963 & 0.954 & 0.936 & \underline{0.839} & 0.843 & 0.854 & 0.837 & 0.912 & 0.551 & 0.867 & 0.848 & 0.526 & 0.820 & 0.802 & 7.2 & 0.980 & 0.849 & 0.979 & 0.687 & 0.751 & \textbf{0.943} & \textbf{0.939} & 0.940 & 0.866 & 0.774 & 0.889 & 0.871 & 6.4 & 0.834 & 6.8 \\
\dotMedCT Swin UNETR & 63.1 M & 0.908 & 0.891 & 0.810 & 0.662 & 0.713 & 0.791 & 0.751 & 0.822 & 0.366 & 0.774 & 0.717 & 0.374 & 0.680 & 0.687 & 11.3 & 0.967 & 0.854 & 0.978 & 0.768 & 0.794 & 0.895 & 0.907 & 0.808 & 0.635 & 0.623 & 0.829 & 0.789 & 12.0 & 0.733 & 11.6 \\
\dotMedMRI MARS & 73.7 M & 0.913 & 0.931 & 0.811 & 0.773 & 0.814 & 0.804 & 0.736 & 0.862 & 0.312 & 0.794 & 0.794 & 0.304 & 0.762 & 0.701 & 10.5 & 0.981 & 0.864 & 0.982 & 0.787 & 0.810 & 0.911 & 0.902 & 0.891 & 0.786 & 0.640 & 0.840 & 0.822 & 10.6 & 0.756 & 10.5 \\
\dotMedBoth 3DINO & 43.0 M & 0.974 & 0.955 & 0.910 & 0.784 & 0.852 & 0.858 & 0.831 & 0.893 & 0.587 & 0.871 & 0.833 & 0.496 & 0.801 & 0.800 & 8.2 & \textbf{0.986} & 0.888 & 0.986 & 0.819 & 0.849 & 0.918 & 0.913 & 0.929 & 0.875 & 0.756 & 0.891 & 0.874 & 7.5 & 0.834 & 7.9 \\
\midrule \dotMedCT SNIP (MedDINOv3) & 5.0 M & 0.975 & 0.957 & 0.936 & 0.823 & \underline{0.879} & 0.899 & 0.879 & 0.905 & \textbf{0.626} & 0.876 & 0.844 & 0.437 & 0.810 & 0.818 & 5.7 & \textbf{0.986} & 0.896 & \textbf{0.988} & 0.853 & 0.871 & 0.917 & 0.918 & 0.941 & 0.889 & 0.772 & 0.888 & 0.882 & 6.4 & 0.847 & 6.0 \\
\dotNatural SNIP (DINOv3) & 5.0 M & 0.975 & 0.954 & 0.935 & 0.834 & 0.878 & 0.900 & 0.879 & \textbf{0.940} & 0.608 & 0.873 & 0.853 & 0.521 & 0.825 & \underline{0.826} & 4.4 & \textbf{0.986} & 0.896 & \textbf{0.988} & 0.853 & 0.872 & 0.914 & 0.918 & \textbf{0.947} & \underline{0.890} & 0.779 & 0.891 & 0.885 & 4.4 & \underline{0.853} & 4.4 \\
\dotNatural SNIP (V-JEPA) & 5.0 M & \textbf{0.977} & \textbf{0.959} & \textbf{0.941} & \textbf{0.840} & \textbf{0.888} & \underline{0.906} & \underline{0.885} & 0.911 & \underline{0.615} & 0.877 & 0.876 & \textbf{0.586} & \textbf{0.852} & \textbf{0.832} & \textbf{2.8} & \textbf{0.986} & \textbf{0.904} & \textbf{0.988} & \textbf{0.866} & \textbf{0.881} & 0.926 & \underline{0.928} & \textbf{0.947} & \textbf{0.891} & 0.778 & 0.891 & \textbf{0.888} & \textbf{2.8} & \textbf{0.857} & \textbf{2.8} \\
\bottomrule
\end{tabular}%
}
\label{tab:main-full}
\end{table*}

%% file: tables/main-nsd-full.tex
\begin{table*}[tp]
\centering
\caption{\textbf{Full data comparison of SNIP with competing baselines using Normalized Surface Dice.} Columns report NSD (tolerance $\tau{=}3$\,mm) for each target, together with dataset level averages, overall average NSD, and average rank. ``Train. Param.'' is the number of trainable parameters. Bold and underlined values indicate the best and second best results, respectively. Higher NSD and lower rank indicate better performance. Predictions are identical to those in Table~\ref{tab:main-full}; only the metric differs. Color dots mark the method category: \dotScratch 3D from-scratch, \dotNatural 2D natural image/video foundation model, \dotMedCT 3D medical foundation model (CT-pretrained), \dotMedMRI 3D medical foundation model (MRI-pretrained), and \dotMedBoth 3D medical foundation model (CT$+$MRI-pretrained).}
\setlength{\tabcolsep}{2pt}
\resizebox{\textwidth}{!}{%
\begin{tabular}{l c ccccccccccccc cc ccccccccccc cc cc}
\toprule
\makecell[l]{Method\\(Full data)} & \makecell{Train.\\Param.} & \multicolumn{13}{c}{CT / CBCT} & \multicolumn{2}{c}{CT/CBCT Ave.} & \multicolumn{11}{c}{MRI} & \multicolumn{2}{c}{MRI Ave.} & \multicolumn{2}{c}{Overall} \\
\cmidrule(lr){3-15} \cmidrule(lr){16-17} \cmidrule(lr){18-28} \cmidrule(lr){29-30} \cmidrule(lr){31-32}
& & \multicolumn{5}{c}{D1} & \multicolumn{2}{c}{D2} & \multicolumn{1}{c}{D3} & \multicolumn{1}{c}{D4} & \multicolumn{1}{c}{D5} & \multicolumn{3}{c}{D6} & & & \multicolumn{5}{c}{D8} & \multicolumn{2}{c}{D9} & \multicolumn{2}{c}{D10} & \multicolumn{1}{c}{D11} & \multicolumn{1}{c}{D12} & & & & \\
\cmidrule(lr){3-7} \cmidrule(lr){8-9} \cmidrule(lr){10-10} \cmidrule(lr){11-11} \cmidrule(lr){12-12} \cmidrule(lr){13-15} \cmidrule(lr){18-22} \cmidrule(lr){23-24} \cmidrule(lr){25-26} \cmidrule(lr){27-27} \cmidrule(lr){28-28}
& & Liv & Spl & Sto & Pan & Gall & Art & Vein & Bone & Lip & Oral & LgB & Sig & SmB & NSD & Rank & Fem & FemC & Tib & TibC & Pat & FHL & FHR & Bla & Rec & Anu & Myo & NSD & Rank & NSD & Rank \\
\midrule \dotScratch nnU-Net & 30.7 M & 0.969 & \underline{0.980} & \underline{0.936} & 0.862 & 0.902 & \underline{0.968} & \textbf{0.950} & 0.845 & 0.702 & \textbf{0.811} & \underline{0.888} & 0.628 & 0.871 & 0.840 & 4.6 & 0.998 & \underline{0.997} & \underline{0.998} & \underline{0.996} & \underline{0.996} & 0.923 & 0.920 & \underline{0.947} & 0.865 & 0.779 & \textbf{0.884} & \textbf{0.897} & 4.0 & 0.866 & 4.3 \\
\dotScratch MedNeXt & 17.6 M & 0.967 & 0.979 & 0.928 & 0.853 & 0.890 & 0.966 & \underline{0.949} & 0.816 & 0.714 & 0.787 & 0.878 & \underline{0.655} & \textbf{0.879} & 0.834 & 6.0 & 0.989 & \underline{0.997} & 0.997 & \textbf{0.997} & \underline{0.996} & 0.924 & 0.926 & 0.938 & 0.802 & 0.733 & 0.782 & 0.861 & 8.2 & 0.846 & 7.0 \\
\dotNatural Med-SA & 15.0 M & 0.838 & 0.900 & 0.547 & 0.473 & 0.608 & 0.710 & 0.702 & 0.672 & 0.382 & 0.491 & 0.514 & 0.336 & 0.524 & 0.564 & 12.8 & 0.922 & 0.919 & 0.914 & 0.809 & 0.912 & 0.746 & 0.775 & 0.729 & 0.584 & 0.548 & 0.809 & 0.734 & 12.4 & 0.641 & 12.6 \\
\dotNatural 3DSAM-adapter & 22.3 M & 0.465 & 0.418 & 0.194 & 0.105 & 0.197 & 0.550 & 0.513 & 0.489 & 0.310 & 0.306 & 0.385 & 0.084 & 0.389 & 0.366 & 14.0 & 0.284 & 0.955 & 0.393 & 0.965 & 0.980 & 0.618 & 0.667 & 0.333 & 0.037 & 0.001 & 0.014 & 0.312 & 14.0 & 0.341 & 14.0 \\
\dotNatural SegDINO & 3.7 M & 0.843 & 0.873 & 0.669 & 0.542 & 0.612 & 0.767 & 0.756 & \textbf{0.956} & 0.608 & 0.649 & 0.566 & 0.331 & 0.559 & 0.695 & 9.7 & 0.990 & 0.996 & 0.988 & 0.992 & 0.989 & 0.906 & 0.885 & 0.849 & 0.810 & 0.703 & 0.813 & 0.846 & 9.4 & 0.764 & 9.5 \\
\dotMedCT STU-Net & 58.2 M & \textbf{0.972} & \textbf{0.981} & \underline{0.936} & 0.862 & \underline{0.929} & \underline{0.968} & 0.948 & 0.893 & 0.719 & 0.789 & \textbf{0.892} & 0.516 & 0.875 & 0.843 & \underline{3.9} & \underline{0.999} & \textbf{0.998} & \textbf{1.000} & \textbf{0.997} & \textbf{0.997} & 0.913 & 0.909 & 0.945 & \textbf{0.876} & \underline{0.781} & \underline{0.881} & \underline{0.896} & \underline{3.2} & 0.867 & \underline{3.6} \\
\dotMedCT VoCo & 30.7 M & \underline{0.970} & \textbf{0.981} & 0.935 & \underline{0.867} & 0.927 & 0.967 & \underline{0.949} & 0.840 & 0.723 & \underline{0.793} & \underline{0.888} & 0.578 & 0.872 & 0.838 & 4.2 & 0.995 & \underline{0.997} & 0.995 & \textbf{0.997} & \underline{0.996} & 0.927 & 0.928 & 0.946 & 0.868 & 0.760 & \underline{0.881} & 0.894 & 4.7 & 0.864 & 4.5 \\
\dotMedCT VISTA3D & 217.6 M & 0.945 & 0.979 & \underline{0.936} & \underline{0.867} & 0.896 & 0.940 & 0.930 & 0.881 & 0.637 & 0.756 & 0.843 & 0.583 & 0.837 & 0.815 & 7.6 & 0.994 & 0.993 & 0.990 & 0.930 & 0.955 & \textbf{0.940} & \textbf{0.938} & 0.946 & 0.844 & 0.775 & 0.828 & 0.882 & 6.2 & 0.845 & 7.0 \\
\dotMedCT Swin UNETR & 63.1 M & 0.781 & 0.884 & 0.750 & 0.671 & 0.739 & 0.796 & 0.767 & 0.718 & 0.491 & 0.658 & 0.679 & 0.406 & 0.683 & 0.667 & 10.8 & 0.918 & 0.990 & 0.965 & 0.966 & 0.968 & 0.863 & 0.888 & 0.765 & 0.598 & 0.611 & 0.745 & 0.775 & 12.2 & 0.716 & 11.5 \\
\dotMedMRI MARS & 73.7 M & 0.794 & 0.940 & 0.737 & 0.786 & 0.859 & 0.806 & 0.714 & 0.708 & 0.376 & 0.684 & 0.773 & 0.291 & 0.774 & 0.661 & 11.2 & 0.969 & 0.995 & 0.981 & 0.983 & 0.978 & 0.893 & 0.881 & 0.870 & 0.762 & 0.632 & 0.751 & 0.813 & 11.0 & 0.730 & 11.1 \\
\dotMedBoth 3DINO & 43.0 M & 0.961 & 0.974 & 0.896 & 0.807 & 0.897 & 0.897 & 0.879 & 0.858 & 0.702 & 0.768 & 0.810 & 0.568 & 0.818 & 0.809 & 8.1 & \textbf{1.000} & \textbf{0.998} & \textbf{1.000} & 0.994 & 0.994 & 0.895 & 0.893 & 0.929 & 0.859 & 0.752 & 0.841 & 0.876 & 7.6 & 0.839 & 7.9 \\
\midrule \dotMedCT SNIP (MedDINOv3) & 5.0 M & 0.969 & 0.979 & 0.932 & 0.847 & 0.928 & 0.967 & 0.947 & 0.881 & \textbf{0.748} & 0.784 & 0.831 & 0.499 & 0.831 & 0.837 & 5.5 & \textbf{1.000} & \textbf{0.998} & \textbf{1.000} & \underline{0.996} & \underline{0.996} & 0.915 & 0.909 & 0.941 & 0.867 & 0.772 & 0.857 & 0.889 & 5.5 & 0.860 & 5.5 \\
\dotNatural SNIP (DINOv3) & 5.0 M & 0.967 & 0.974 & 0.929 & 0.859 & 0.926 & 0.967 & \underline{0.949} & \underline{0.932} & 0.726 & 0.778 & 0.845 & 0.591 & 0.849 & \underline{0.848} & 4.2 & \textbf{1.000} & \textbf{0.998} & \textbf{1.000} & \underline{0.996} & \underline{0.996} & 0.915 & 0.911 & \textbf{0.951} & 0.867 & \textbf{0.785} & 0.860 & 0.893 & 3.7 & \underline{0.868} & 4.0 \\
\dotNatural SNIP (V-JEPA) & 5.0 M & \textbf{0.972} & \underline{0.980} & \textbf{0.939} & \textbf{0.870} & \textbf{0.948} & \textbf{0.969} & \textbf{0.950} & 0.890 & \underline{0.733} & 0.785 & 0.878 & \textbf{0.675} & \underline{0.878} & \textbf{0.853} & \textbf{2.3} & \textbf{1.000} & \textbf{0.998} & \textbf{1.000} & \underline{0.996} & \textbf{0.997} & \underline{0.930} & \underline{0.933} & \textbf{0.951} & \underline{0.873} & 0.766 & 0.872 & \underline{0.896} & \textbf{2.9} & \textbf{0.873} & \textbf{2.6} \\
\bottomrule
\end{tabular}
}
\label{tab:main-nsd-full}
\end{table*}

%% file: tables/sweep-word.tex
\begin{table*}[tp]
\centering
\caption{\textbf{Quantitative performance on the WORD dataset.} DSC is reported across 16 abdominal organs under 5-shot, 20-shot, and full-data training. Results are reported from a single run for each training regime. Bold values indicate the best result for each organ within each data regime, and the last column reports the average DSC. Organ labels: Liv: liver, Spl: spleen, L/R.Kid: left/right kidney, Sto: stomach, Gall: gallbladder, Eso: esophagus, Pan: pancreas, Duo: duodenum, Col: colon, Int: intestine, Adr: adrenal, Rec: rectum, Bla: bladder, and L/R.FH: left/right femoral head.}
\setlength{\tabcolsep}{3pt}
\resizebox{\textwidth}{!}{%
\begin{tabular}{lccccccccccccccccc}
\toprule
Method & Liv & Spl & L.Kid & R.Kid & Sto & Gall & Eso & Pan & Duo & Col & Int & Adr & Rec & Bla & L.FH & R.FH & Mean \\
\midrule
\multicolumn{18}{l}{\textit{5-shot}} \\
nnU-Net & 0.958 & 0.955 & 0.946 & 0.935 & 0.875 & 0.569 & 0.708 & 0.777 & 0.593 & 0.809 & 0.842 & 0.670 & 0.656 & 0.881 & 0.412 & 0.534 & 0.757 \\
STU-Net & 0.961 & \textbf{0.957} & 0.945 & 0.927 & 0.900 & 0.616 & 0.717 & \textbf{0.786} & 0.618 & 0.815 & 0.852 & \textbf{0.684} & \textbf{0.680} & 0.921 & 0.502 & 0.368 & 0.766 \\
Swin UNETR & 0.914 & 0.772 & 0.831 & 0.890 & 0.727 & 0.500 & 0.528 & 0.547 & 0.412 & 0.705 & 0.761 & 0.419 & 0.581 & 0.844 & 0.838 & 0.808 & 0.692 \\
3DINO & 0.943 & 0.897 & 0.930 & 0.925 & 0.820 & 0.565 & 0.607 & 0.678 & 0.506 & 0.731 & 0.800 & 0.522 & 0.615 & 0.889 & \textbf{0.901} & \textbf{0.906} & 0.765 \\
Med-SA & 0.867 & 0.797 & 0.477 & 0.444 & 0.500 & 0.000 & 0.000 & 0.000 & 0.000 & 0.418 & 0.344 & 0.000 & 0.025 & 0.774 & 0.012 & 0.052 & 0.294 \\
SNIP & \textbf{0.962} & 0.951 & \textbf{0.953} & \textbf{0.954} & \textbf{0.918} & \textbf{0.630} & \textbf{0.747} & \textbf{0.786} & \textbf{0.627} & \textbf{0.820} & \textbf{0.863} & 0.663 & 0.676 & \textbf{0.930} & 0.458 & 0.567 & \textbf{0.782} \\
\midrule
\multicolumn{18}{l}{\textit{20-shot}} \\
nnU-Net & 0.965 & 0.959 & 0.956 & 0.956 & 0.911 & 0.719 & 0.785 & 0.826 & 0.667 & 0.868 & 0.882 & 0.717 & \textbf{0.797} & 0.942 & 0.615 & 0.653 & 0.826 \\
STU-Net & 0.965 & 0.959 & \textbf{0.956} & \textbf{0.957} & 0.922 & 0.720 & 0.793 & 0.834 & 0.688 & 0.872 & 0.888 & \textbf{0.721} & 0.794 & 0.943 & 0.548 & 0.650 & 0.826 \\
Swin UNETR & 0.943 & 0.917 & 0.938 & 0.946 & 0.851 & 0.606 & 0.612 & 0.725 & 0.532 & 0.786 & 0.811 & 0.614 & 0.676 & 0.900 & 0.853 & 0.856 & 0.785 \\
3DINO & 0.958 & 0.938 & 0.936 & 0.940 & 0.886 & 0.590 & 0.016 & 0.772 & 0.563 & 0.813 & 0.842 & 0.016 & 0.707 & 0.928 & \textbf{0.902} & \textbf{0.915} & 0.733 \\
Med-SA & 0.593 & 0.672 & 0.450 & 0.281 & 0.374 & 0.000 & 0.000 & 0.000 & 0.013 & 0.548 & 0.529 & 0.000 & 0.000 & 0.551 & 0.782 & 0.672 & 0.341 \\
SNIP & \textbf{0.966} & \textbf{0.960} & 0.955 & 0.955 & \textbf{0.927} & \textbf{0.792} & \textbf{0.795} & \textbf{0.840} & \textbf{0.689} & \textbf{0.874} & \textbf{0.892} & 0.716 & 0.769 & \textbf{0.949} & 0.722 & 0.703 & \textbf{0.844} \\
\midrule
\multicolumn{18}{l}{\textit{full}} \\
nnU-Net & 0.967 & \textbf{0.962} & \textbf{0.959} & \textbf{0.960} & \textbf{0.933} & 0.745 & \textbf{0.821} & \textbf{0.850} & \textbf{0.718} & 0.879 & 0.893 & 0.732 & 0.793 & 0.947 & 0.658 & 0.705 & 0.845 \\
STU-Net & 0.967 & 0.961 & \textbf{0.959} & \textbf{0.960} & \textbf{0.933} & \textbf{0.769} & 0.820 & 0.849 & 0.713 & 0.880 & 0.893 & \textbf{0.736} & 0.797 & 0.948 & 0.685 & 0.757 & 0.852 \\
Swin UNETR & 0.951 & 0.937 & 0.937 & 0.943 & 0.879 & 0.611 & 0.567 & 0.746 & 0.599 & 0.798 & 0.827 & 0.582 & 0.709 & 0.907 & 0.630 & 0.673 & 0.769 \\
3DINO & 0.962 & 0.952 & 0.953 & 0.953 & 0.915 & 0.633 & 0.621 & 0.792 & 0.607 & 0.818 & 0.845 & 0.000 & 0.712 & 0.930 & \textbf{0.910} & \textbf{0.915} & 0.782 \\
Med-SA & 0.901 & 0.902 & 0.843 & 0.890 & 0.716 & 0.000 & 0.323 & 0.327 & 0.377 & 0.681 & 0.636 & 0.000 & 0.562 & 0.831 & 0.810 & 0.838 & 0.602 \\
SNIP & \textbf{0.969} & \textbf{0.962} & \textbf{0.959} & 0.959 & 0.931 & 0.754 & 0.818 & 0.847 & 0.699 & \textbf{0.882} & \textbf{0.896} & 0.735 & \textbf{0.807} & \textbf{0.950} & 0.752 & 0.784 & \textbf{0.857} \\
\bottomrule
\end{tabular}%
}
\label{tab:sweep-word}
\end{table*}

%% file: tables/sweep-amos.tex
\begin{table*}[tp]
\centering
\caption{\textbf{Quantitative performance on the AMOS-CT dataset.} DSC is reported across 15 abdominal organs under 5-shot, 20-shot, and full-data training. Results are reported from a single run for each training regime. Bold values indicate the best result for each organ within each data regime, and the last column reports the mean DSC. Organ labels: Spl: spleen, R/L.Kid: right/left kidney, Gall: gallbladder, Eso: esophagus, Liv: liver, Sto: stomach, Aor: aorta, IVC: inferior vena cava, Pan: pancreas, R/L.Adr: right/left adrenal gland, Duo: duodenum, Bla: bladder, and Pro: prostate/uterus.}
\setlength{\tabcolsep}{3pt}
\resizebox{\textwidth}{!}{%
\begin{tabular}{lcccccccccccccccc}
\toprule
Method & Spl & R.Kid & L.Kid & Gall & Eso & Liv & Sto & Aor & IVC & Pan & R.Adr & L.Adr & Duo & Bla & Pro & Mean \\
\midrule
\multicolumn{17}{l}{\textit{5-shot}} \\
nnU-Net & 0.890 & 0.904 & 0.887 & 0.671 & 0.748 & 0.933 & 0.598 & 0.916 & 0.862 & 0.670 & 0.644 & 0.549 & 0.609 & 0.667 & 0.491 & 0.736 \\
STU-Net & 0.918 & 0.932 & \textbf{0.939} & 0.742 & 0.772 & 0.943 & 0.668 & \textbf{0.946} & \textbf{0.882} & \textbf{0.782} & \textbf{0.697} & \textbf{0.680} & 0.706 & \textbf{0.752} & 0.505 & 0.791 \\
Swin UNETR & 0.632 & 0.582 & 0.579 & 0.488 & 0.260 & 0.860 & 0.439 & 0.626 & 0.473 & 0.338 & 0.331 & 0.181 & 0.282 & 0.488 & 0.427 & 0.466 \\
3DINO & 0.870 & 0.858 & 0.823 & 0.666 & 0.655 & 0.934 & 0.674 & 0.895 & 0.792 & 0.648 & 0.606 & 0.463 & 0.546 & 0.702 & 0.549 & 0.713 \\
Med-SA & 0.431 & 0.286 & 0.389 & 0.006 & 0.031 & 0.647 & 0.007 & 0.540 & 0.292 & 0.106 & 0.000 & 0.000 & 0.155 & 0.000 & 0.000 & 0.193 \\
SNIP & \textbf{0.919} & \textbf{0.937} & 0.926 & \textbf{0.789} & \textbf{0.789} & \textbf{0.946} & \textbf{0.749} & 0.935 & 0.876 & 0.779 & 0.677 & 0.604 & \textbf{0.726} & 0.733 & \textbf{0.622} & \textbf{0.801} \\
\midrule
\multicolumn{17}{l}{\textit{20-shot}} \\
nnU-Net & 0.938 & 0.956 & \textbf{0.954} & 0.839 & 0.845 & 0.953 & 0.878 & \textbf{0.962} & \textbf{0.911} & 0.863 & 0.785 & \textbf{0.791} & 0.796 & 0.813 & 0.789 & 0.872 \\
STU-Net & 0.945 & 0.949 & 0.946 & \textbf{0.852} & \textbf{0.857} & 0.960 & 0.897 & 0.960 & 0.906 & 0.867 & 0.788 & 0.789 & 0.802 & \textbf{0.823} & 0.822 & 0.878 \\
Swin UNETR & 0.814 & 0.800 & 0.826 & 0.655 & 0.000 & 0.913 & 0.702 & 0.842 & 0.683 & 0.601 & 0.000 & 0.000 & 0.305 & 0.670 & 0.597 & 0.560 \\
3DINO & 0.913 & 0.936 & 0.924 & 0.775 & 0.747 & 0.950 & 0.826 & 0.937 & 0.851 & 0.770 & 0.692 & 0.641 & 0.666 & 0.773 & 0.661 & 0.804 \\
Med-SA & 0.551 & 0.378 & 0.469 & 0.000 & 0.000 & 0.808 & 0.369 & 0.417 & 0.346 & 0.071 & 0.000 & 0.000 & 0.001 & 0.434 & 0.186 & 0.269 \\
SNIP & \textbf{0.969} & \textbf{0.960} & 0.951 & 0.850 & 0.848 & \textbf{0.965} & \textbf{0.905} & 0.960 & \textbf{0.911} & \textbf{0.876} & \textbf{0.795} & 0.761 & \textbf{0.806} & 0.813 & \textbf{0.834} & \textbf{0.880} \\
\midrule
\multicolumn{17}{l}{\textit{full}} \\
nnU-Net & 0.975 & \textbf{0.970} & 0.968 & 0.899 & \textbf{0.885} & 0.975 & 0.927 & \textbf{0.966} & \textbf{0.928} & 0.891 & \textbf{0.824} & \textbf{0.819} & 0.854 & 0.897 & 0.867 & 0.910 \\
STU-Net & 0.976 & 0.969 & \textbf{0.969} & 0.890 & 0.881 & \textbf{0.977} & 0.937 & 0.965 & 0.924 & 0.889 & 0.823 & 0.816 & 0.851 & 0.900 & 0.865 & 0.909 \\
Swin UNETR & 0.889 & 0.870 & 0.882 & 0.620 & 0.000
& 0.935 & 0.732 & 0.793 & 0.577 & 0.593 & 0.000
& 0.000 & 0.067 & 0.684 & 0.583 & 0.547 \\
3DINO & 0.956 & 0.958 & 0.952 & 0.828 & 0.742 & 0.966 & 0.881 & 0.942 & 0.871 & 0.812 & 0.327 & 0.335 & 0.696 & 0.816 & 0.744 & 0.788 \\
Med-SA & 0.803 & 0.828 & 0.783 & 0.427 & 0.487 & 0.912 & 0.549 & 0.752 & 0.565 & 0.383 & 0.000 & 0.091 & 0.367 & 0.608 & 0.300 & 0.524 \\
SNIP & \textbf{0.978} & 0.966 & 0.958 & \textbf{0.917} & 0.868 & \textbf{0.977} & \textbf{0.939} & 0.964 & 0.924 & \textbf{0.893} & 0.820 & 0.815 & \textbf{0.856} & \textbf{0.933} & \textbf{0.879} & \textbf{0.913} \\
\bottomrule
\end{tabular}%
}
\label{tab:sweep-amos}
\end{table*}

%% file: tables/voco-peft.tex
\begin{table*}[tp]
\centering
\caption{\textbf{Parameter-efficient adaptation of the VoCo backbone.} DSC and NSD are reported under 5-shot, 20-shot, and full-data training using the same predictions. We compare full end-to-end finetuning (\emph{full finetune}), decoder finetuning with LoRA adaptation of the frozen encoder (\emph{DecLoRA}), and LoRA adaptation with the backbone otherwise frozen (\emph{LoRA}). Bold values indicate the best result and underlined values indicate the second best in each column. \emph{Ave.} reports the mean DSC or NSD across all tasks.}
\setlength{\tabcolsep}{4pt}
\begin{tabular}{lcccccccccccccc}
\toprule
Method & Param. & D1 & D2 & D3 & D4 & D5 & D6 & D8 & D9 & D10 & D11 & D12 & Ave. \\
\midrule
\multicolumn{14}{l}{\textbf{DSC}} \\
\midrule
\multicolumn{14}{l}{\emph{5-shot}} \\
VoCo (full fine-tune) & 30.7\,M & 0.814 & \textbf{0.875} & \textbf{0.573} & 0.393 & \underline{0.787} & \textbf{0.537} & \underline{0.880} & \textbf{0.904} & \textbf{0.717} & \underline{0.428} & \underline{0.812} & 0.702 \\
\quad$+$ LoRA & 1.0\,M & \textbf{0.851} & 0.849 & \underline{0.549} & \textbf{0.411} & 0.770 & 0.496 & 0.875 & 0.895 & 0.694 & 0.370 & 0.805 & 0.688 \\
\quad$+$ DecLoRA & 17.2\,M & \underline{0.839} & \underline{0.869} & \textbf{0.573} & \underline{0.403} & \textbf{0.801} & \underline{0.504} & \textbf{0.888} & \underline{0.903} & \underline{0.712} & \textbf{0.453} & \textbf{0.813} & 0.705 \\
\midrule
\multicolumn{14}{l}{\emph{20-shot}} \\
VoCo (full fine-tune) & 30.7\,M & 0.890 & \textbf{0.881} & \textbf{0.781} & \textbf{0.482} & \textbf{0.862} & \textbf{0.582} & \textbf{0.911} & \underline{0.911} & \textbf{0.858} & \underline{0.671} & \textbf{0.885} & 0.792 \\
\quad$+$ LoRA & 1.0\,M & \underline{0.893} & 0.856 & \underline{0.739} & \underline{0.477} & 0.845 & 0.565 & 0.902 & \textbf{0.914} & 0.829 & 0.663 & 0.881 & 0.779 \\
\quad$+$ DecLoRA & 17.2\,M & \textbf{0.898} & \underline{0.876} & 0.736 & 0.447 & \underline{0.859} & \underline{0.579} & \underline{0.910} & \underline{0.911} & \underline{0.840} & \textbf{0.682} & \underline{0.883} & 0.784 \\
\midrule
\multicolumn{14}{l}{\emph{full supervision}} \\
VoCo (full fine-tune) & 30.7\,M & \textbf{0.915} & \textbf{0.897} & \underline{0.865} & \textbf{0.611} & \textbf{0.880} & \textbf{0.739} & \textbf{0.920} & \textbf{0.927} & \textbf{0.915} & \textbf{0.773} & \underline{0.897} & 0.849 \\
\quad$+$ LoRA & 1.0\,M & \underline{0.910} & 0.870 & 0.857 & 0.588 & \textbf{0.880} & 0.692 & \underline{0.912} & \underline{0.923} & 0.883 & \underline{0.759} & 0.895 & 0.834 \\
\quad$+$ DecLoRA & 17.2\,M & \underline{0.910} & \underline{0.894} & \textbf{0.867} & \underline{0.601} & \underline{0.875} & \underline{0.724} & \textbf{0.920} & \textbf{0.927} & \underline{0.907} & \textbf{0.773} & \textbf{0.898} & 0.845 \\
\midrule
\multicolumn{14}{l}{\textbf{Normalized Surface Dice (NSD, $\tau{=}3$\,mm)}} \\
\midrule
\multicolumn{14}{l}{\emph{5-shot}} \\
VoCo (full fine-tune) & 30.7\,M & 0.814 & \textbf{0.944} & \textbf{0.574} & 0.523 & \underline{0.627} & \textbf{0.562} & \underline{0.966} & \textbf{0.893} & \textbf{0.689} & \underline{0.440} & \textbf{0.731} & 0.706 \\
\quad$+$ LoRA & 1.0\,M & \textbf{0.856} & 0.926 & 0.553 & \textbf{0.556} & 0.599 & 0.519 & 0.965 & \underline{0.878} & 0.659 & 0.363 & 0.692 & 0.688 \\
\quad$+$ DecLoRA & 17.2\,M & \underline{0.844} & \underline{0.936} & \underline{0.569} & \underline{0.534} & \textbf{0.643} & \underline{0.522} & \textbf{0.976} & \textbf{0.893} & \underline{0.677} & \textbf{0.460} & \underline{0.726} & 0.707 \\
\midrule
\multicolumn{14}{l}{\emph{20-shot}} \\
VoCo (full fine-tune) & 30.7\,M & 0.902 & \textbf{0.950} & \textbf{0.743} & \textbf{0.625} & \textbf{0.747} & \underline{0.617} & \textbf{0.995} & 0.902 & \textbf{0.839} & \underline{0.676} & \textbf{0.852} & 0.804 \\
\quad$+$ LoRA & 1.0\,M & \underline{0.907} & 0.938 & \underline{0.695} & \underline{0.617} & 0.705 & 0.593 & 0.988 & \underline{0.904} & 0.799 & 0.658 & 0.811 & 0.783 \\
\quad$+$ DecLoRA & 17.2\,M & \textbf{0.910} & \underline{0.947} & 0.694 & 0.581 & \underline{0.737} & \textbf{0.623} & \underline{0.993} & \textbf{0.906} & \underline{0.817} & \textbf{0.683} & \underline{0.837} & 0.793 \\
\midrule
\multicolumn{14}{l}{\emph{full supervision}} \\
VoCo (full fine-tune) & 30.7\,M & \textbf{0.936} & \textbf{0.958} & \textbf{0.840} & \textbf{0.723} & \textbf{0.793} & \textbf{0.780} & \underline{0.996} & \textbf{0.928} & \textbf{0.907} & \underline{0.760} & \textbf{0.881} & 0.864 \\
\quad$+$ LoRA & 1.0\,M & 0.927 & 0.949 & 0.821 & 0.691 & \underline{0.786} & 0.709 & 0.994 & 0.917 & 0.865 & 0.739 & 0.844 & 0.840 \\
\quad$+$ DecLoRA & 17.2\,M & \underline{0.930} & \underline{0.957} & \underline{0.839} & \underline{0.718} & 0.780 & \underline{0.753} & \textbf{0.998} & \underline{0.926} & \underline{0.899} & \textbf{0.766} & \underline{0.871} & 0.858 \\
\bottomrule
\end{tabular}
\label{tab:voco-peft}
\end{table*}

%% file: tables/cmax-vjepa.tex
\begin{table*}[tp]
\centering
\caption{\textbf{Decoder width comparison with the V-JEPA backbone.} DSC and NSD are reported under 5-shot, 20-shot, and full-data training. We compare the default $c_{\max}=128$ decoder (SNIP-C128) with a narrow $c_{\max}=8$ decoder (SNIP-C8). Bold values indicate the better result and underlined values indicate the other setting in each column. \emph{Ave.} reports the mean across all tasks.}
\setlength{\tabcolsep}{4pt}
\begin{tabular}{lcccccccccccccc}
\toprule
Method & Param. & D1 & D2 & D3 & D4 & D5 & D6 & D8 & D9 & D10 & D11 & D12 & Ave. \\
\midrule
\multicolumn{14}{l}{\textbf{DSC}} \\
\midrule
\multicolumn{14}{l}{\emph{5-shot}} \\
SNIP-C128 (V-JEPA) & 5.0\,M & \underline{0.834} & \underline{0.869} & \textbf{0.609} & \textbf{0.475} & \underline{0.807} & \underline{0.545} & \underline{0.898} & \textbf{0.909} & \underline{0.718} & \textbf{0.492} & \textbf{0.847} & 0.728 \\
SNIP-C8 (V-JEPA) & 3.7\,M & \textbf{0.836} & \textbf{0.870} & \underline{0.586} & \underline{0.467} & \textbf{0.810} & \textbf{0.564} & \textbf{0.900} & \underline{0.908} & \textbf{0.735} & \underline{0.443} & \underline{0.845} & 0.724 \\
\midrule
\multicolumn{14}{l}{\emph{20-shot}} \\
SNIP-C128 (V-JEPA) & 5.0\,M & \textbf{0.897} & \textbf{0.885} & \textbf{0.790} & \underline{0.528} & \underline{0.856} & \textbf{0.612} & \textbf{0.913} & \underline{0.912} & \underline{0.850} & \underline{0.653} & \textbf{0.886} & 0.798 \\
SNIP-C8 (V-JEPA) & 3.7\,M & \underline{0.896} & \underline{0.882} & \underline{0.763} & \textbf{0.539} & \textbf{0.857} & \underline{0.599} & \textbf{0.913} & \textbf{0.913} & \textbf{0.856} & \textbf{0.685} & \underline{0.885} & 0.799 \\
\midrule
\multicolumn{14}{l}{\emph{full supervision}} \\
SNIP-C128 (V-JEPA) & 5.0\,M & \textbf{0.921} & \textbf{0.896} & \textbf{0.911} & \underline{0.615} & \underline{0.877} & \textbf{0.771} & \textbf{0.925} & \underline{0.927} & \textbf{0.919} & \underline{0.778} & \underline{0.891} & 0.857 \\
SNIP-C8 (V-JEPA) & 3.7\,M & \underline{0.919} & \underline{0.893} & \textbf{0.911} & \textbf{0.618} & \textbf{0.880} & \underline{0.744} & \underline{0.924} & \textbf{0.928} & \textbf{0.919} & \textbf{0.781} & \textbf{0.892} & 0.855 \\
\midrule
\multicolumn{14}{l}{\textbf{NSD, $\tau{=}3$\,mm}} \\
\midrule
\multicolumn{14}{l}{\emph{5-shot}} \\
SNIP-C128 (V-JEPA) & 5.0\,M & \textbf{0.838} & \underline{0.937} & \textbf{0.606} & \textbf{0.613} & \underline{0.663} & \underline{0.554} & \underline{0.988} & \textbf{0.901} & \underline{0.696} & \textbf{0.510} & \textbf{0.816} & 0.738 \\
SNIP-C8 (V-JEPA) & 3.7\,M & \underline{0.837} & \textbf{0.938} & \underline{0.586} & \underline{0.599} & \textbf{0.673} & \textbf{0.574} & \textbf{0.989} & \underline{0.900} & \textbf{0.716} & \underline{0.466} & \underline{0.801} & 0.735 \\
\midrule
\multicolumn{14}{l}{\emph{20-shot}} \\
SNIP-C128 (V-JEPA) & 5.0\,M & \textbf{0.911} & \textbf{0.953} & \textbf{0.754} & \underline{0.658} & \underline{0.743} & \textbf{0.645} & \textbf{0.997} & \underline{0.909} & \underline{0.835} & \underline{0.653} & \textbf{0.855} & 0.810 \\
SNIP-C8 (V-JEPA) & 3.7\,M & \textbf{0.911} & \underline{0.952} & \underline{0.732} & \textbf{0.671} & \textbf{0.744} & \underline{0.617} & \textbf{0.997} & \textbf{0.912} & \textbf{0.842} & \textbf{0.691} & \underline{0.846} & 0.810 \\
\midrule
\multicolumn{14}{l}{\emph{full supervision}} \\
SNIP-C128 (V-JEPA) & 5.0\,M & \textbf{0.942} & \underline{0.959} & \underline{0.890} & \textbf{0.733} & \underline{0.785} & \textbf{0.810} & \textbf{0.998} & \textbf{0.931} & \underline{0.912} & \underline{0.766} & \textbf{0.872} & 0.873 \\
SNIP-C8 (V-JEPA) & 3.7\,M & \underline{0.939} & \textbf{0.960} & \textbf{0.896} & \underline{0.732} & \textbf{0.796} & \underline{0.774} & \textbf{0.998} & \underline{0.930} & \textbf{0.913} & \textbf{0.776} & \underline{0.864} & 0.871 \\
\bottomrule
\end{tabular}
\label{tab:cmax-vjepa}
\end{table*}

%% file: tables/cmax-dino.tex
\begin{table*}[tp]
\centering
\footnotesize
\setlength{\tabcolsep}{4pt}
\caption{\textbf{Decoder width comparison with the DINOv3 backbone.} DSC and NSD are reported under 5-shot, 20-shot, and full-data training. We compare the default $c_{\max}=128$ decoder (SNIP-C128) with a narrow $c_{\max}=8$ decoder (SNIP-C8). Bold values indicate the better result and underlined values indicate the other setting in each column. \emph{Ave.} reports the mean across all tasks.}
\begin{tabular}{lcccccccccccccc}
\toprule
Method & Param. & D1 & D2 & D3 & D4 & D5 & D6 & D8 & D9 & D10 & D11 & D12 & Ave. \\
\midrule
\multicolumn{14}{l}{\textbf{DSC}} \\
\midrule
\multicolumn{14}{l}{\emph{5-shot}} \\
SNIP-C128 (DINOv3) & 5.0\,M & \textbf{0.802} & \textbf{0.865} & \underline{0.571} & \textbf{0.477} & \underline{0.747} & \textbf{0.551} & \textbf{0.894} & \underline{0.902} & \textbf{0.748} & \underline{0.130} & \underline{0.855} & 0.686 \\
SNIP-C8 (DINOv3) & 3.7\,M & \underline{0.768} & \underline{0.862} & \textbf{0.578} & \underline{0.457} & \textbf{0.812} & \underline{0.545} & \textbf{0.894} & \textbf{0.907} & \underline{0.746} & \textbf{0.448} & \textbf{0.857} & 0.716 \\
\midrule
\multicolumn{14}{l}{\emph{20-shot}} \\
SNIP-C128 (DINOv3) & 5.0\,M & \underline{0.871} & \textbf{0.876} & \textbf{0.746} & \underline{0.550} & \underline{0.814} & \underline{0.570} & \textbf{0.906} & \textbf{0.882} & \textbf{0.872} & \underline{0.702} & \textbf{0.888} & 0.789 \\
SNIP-C8 (DINOv3) & 3.7\,M & \textbf{0.875} & \underline{0.865} & \underline{0.729} & \textbf{0.560} & \textbf{0.819} & \textbf{0.577} & \underline{0.903} & \underline{0.876} & \underline{0.868} & \textbf{0.709} & \underline{0.867} & 0.786 \\
\midrule
\multicolumn{14}{l}{\emph{full supervision}} \\
SNIP-C128 (DINOv3) & 5.0\,M & \textbf{0.915} & \textbf{0.889} & \textbf{0.940} & \underline{0.608} & \underline{0.873} & \textbf{0.733} & \textbf{0.919} & \textbf{0.916} & \textbf{0.918} & \textbf{0.779} & \textbf{0.891} & 0.853 \\
SNIP-C8 (DINOv3) & 3.7\,M & \underline{0.912} & \underline{0.884} & \underline{0.939} & \textbf{0.617} & \textbf{0.876} & \underline{0.718} & \underline{0.918} & \underline{0.911} & \underline{0.917} & \underline{0.772} & \textbf{0.891} & 0.850 \\
\midrule
\multicolumn{14}{l}{\textbf{NSD, $\tau{=}3$\,mm}} \\
\midrule
\multicolumn{14}{l}{\emph{5-shot}} \\
SNIP-C128 (DINOv3) & 5.0\,M & \textbf{0.788} & \textbf{0.937} & \underline{0.576} & \textbf{0.610} & \underline{0.571} & \textbf{0.558} & \textbf{0.990} & \underline{0.893} & \textbf{0.713} & \underline{0.137} & \textbf{0.815} & 0.690 \\
SNIP-C8 (DINOv3) & 3.7\,M & \underline{0.752} & \textbf{0.937} & \textbf{0.580} & \underline{0.586} & \textbf{0.657} & \underline{0.547} & \underline{0.989} & \textbf{0.899} & \textbf{0.713} & \textbf{0.458} & \underline{0.814} & 0.721 \\
\midrule
\multicolumn{14}{l}{\emph{20-shot}} \\
SNIP-C128 (DINOv3) & 5.0\,M & \underline{0.874} & \textbf{0.948} & \textbf{0.714} & \underline{0.687} & \textbf{0.673} & \underline{0.578} & \textbf{0.995} & \textbf{0.869} & \textbf{0.853} & \underline{0.698} & \textbf{0.862} & 0.796 \\
SNIP-C8 (DINOv3) & 3.7\,M & \textbf{0.877} & \underline{0.944} & \underline{0.696} & \textbf{0.690} & \underline{0.669} & \textbf{0.583} & \underline{0.994} & \underline{0.867} & \underline{0.846} & \textbf{0.702} & \underline{0.788} & 0.787 \\
\midrule
\multicolumn{14}{l}{\emph{full supervision}} \\
SNIP-C128 (DINOv3) & 5.0\,M & \textbf{0.931} & \textbf{0.958} & \underline{0.932} & \underline{0.726} & \underline{0.778} & \textbf{0.762} & \textbf{0.998} & \textbf{0.913} & \textbf{0.909} & \textbf{0.785} & \textbf{0.860} & 0.868 \\
SNIP-C8 (DINOv3) & 3.7\,M & \underline{0.928} & \underline{0.955} & \textbf{0.938} & \textbf{0.739} & \textbf{0.783} & \underline{0.736} & \textbf{0.998} & \underline{0.904} & \underline{0.907} & \underline{0.774} & \underline{0.850} & 0.865 \\
\bottomrule
\end{tabular}
\label{tab:cmax-dino}
\end{table*}

%% file: tables/ablation.tex
\begin{table}[p]
\centering
\caption{\textbf{Ablation study of model development with the V-JEPA backbone.} Ablation results on AMOS-CT and MRISegmenter show the effect of key design components, including the ST-Adapter, multi-scale decoder, and prototype branch. For the 5-shot setting, results are averaged over three random seeds. Each result is shown with 95\% confidence intervals.}
\setlength{\tabcolsep}{4pt}
\resizebox{\columnwidth}{!}{%
\begin{tabular}{cccccc}
\toprule
\multicolumn{6}{l}{\textit{D14: AMOS-CT, V-JEPA, DSC}} \\
ST-Adapter & Multi-scale & Proto. & 5-shot & 20-shot & full \\
\midrule
\xmark & \xmark & \xmark & \ci{0.671}{.018} & \ci{0.811}{.020} & \ci{0.877}{.010} \\
\cmark & \xmark & \xmark & \ci{0.765}{.017} & \ci{0.876}{.015} & \ci{0.913}{.008} \\
\cmark & \cmark & \xmark & \ci{0.769}{.016} & \ci{0.877}{.015} & \ci{0.913}{.008} \\
\cmark & \cmark & \cmark & \ci{\textbf{0.790}}{.015} & \ci{\textbf{0.880}}{.015} & \ci{\textbf{0.913}}{.008} \\
\midrule
\multicolumn{6}{l}{\textit{D15: MRISegmenter, V-JEPA, DSC}} \\
ST-Adapter & Multi-scale & Proto. & 5-shot & 20-shot & full \\
\midrule
\xmark & \xmark & \xmark & \ci{0.899}{.015} & \ci{0.947}{.011} & \ci{0.961}{.008} \\
\cmark & \xmark & \xmark & \ci{0.922}{.014} & \ci{0.962}{.007} & \ci{0.970}{.005} \\
\cmark & \cmark & \xmark & \ci{0.925}{.014} & \ci{0.962}{.007} & \ci{0.970}{.004} \\
\cmark & \cmark & \cmark & \ci{\textbf{0.931}}{.015} & \ci{\textbf{0.962}}{.008} & \ci{\textbf{0.970}}{.004} \\
\bottomrule
\end{tabular}%
}
\label{tab:ablation}
\end{table}

%% file: tables/vitb-regime.tex
\begin{table}[p]
\centering
\caption{\textbf{Effect of V-JEPA backbone scale (ViT-B vs.\ ViT-L).} DSC on
three representative tasks (D1, D10, D12) at 5-shot, 20-shot, and full
supervision, using the identical SNIP adaptation with only the frozen
encoder size varied. Bold marks the better backbone per column. Each result is
reported with a 95\% confidence interval.}
\setlength{\tabcolsep}{5pt}
\resizebox{\columnwidth}{!}{%
\begin{tabular}{lcccc}
\toprule
Method & D1 & D10 & D12 & Ave. \\
\midrule
\multicolumn{5}{l}{\emph{5-shot}} \\
SNIP (V-JEPA ViT-B) & \ci{0.834}{.028} & \ci{0.718}{.048} & \textbf{\ci{0.847}{.013}} & 0.800 \\
SNIP (V-JEPA ViT-L) & \textbf{\ci{0.858}{.026}} & \textbf{\ci{0.779}{.040}} & \ci{0.828}{.014} & \textbf{0.822} \\
\midrule
\multicolumn{5}{l}{\emph{20-shot}} \\
SNIP (V-JEPA ViT-B) & \textbf{\ci{0.897}{.015}} & \ci{0.850}{.026} & \textbf{\ci{0.886}{.008}} & \textbf{0.878} \\
SNIP (V-JEPA ViT-L) & \ci{0.855}{.021} & \textbf{\ci{0.878}{.020}} & \ci{0.875}{.008} & 0.869 \\
\midrule
\multicolumn{5}{l}{\emph{full supervision}} \\
SNIP (V-JEPA ViT-B) & \textbf{\ci{0.921}{.011}} & \textbf{\ci{0.919}{.009}} & \textbf{\ci{0.891}{.008}} & \textbf{0.910} \\
SNIP (V-JEPA ViT-L) & \ci{0.905}{.014} & \ci{0.910}{.010} & \ci{0.883}{.009} & 0.899 \\
\bottomrule
\end{tabular}
}
\label{tab:vitb-regime}
\end{table}

%% file: tables/ablation-adapter-dino.tex
\begin{table}[p]
\centering
\caption{\textbf{Comparison of backbone adaptation with LoRA and ST-Adapter using a frozen DINOv3 backbone.} Both adapters are evaluated with multiple decoder designs on AMOS-CT and MRISegmenter. For the 5-shot setting, results are averaged over three random seeds. Each result is shown with 95\% confidence intervals.}
\setlength{\tabcolsep}{3pt}
\resizebox{\columnwidth}{!}{%
\begin{tabular}{cccccc}
\toprule
\multicolumn{6}{l}{\textit{AMOS-CT, frozen DINOv3 ViT-B/16 backbone, DSC}} \\
Adapter & Multi-scale & Proto & 5-shot & 20-shot & full \\
\midrule
LoRA & \xmark & \xmark & \ci{0.716}{.016} & \ci{0.833}{.018} & \ci{0.888}{.009} \\
LoRA & \cmark & \xmark & \ci{0.708}{.017} & \ci{0.841}{.017} & \ci{0.892}{.009} \\
LoRA & \cmark & \cmark & \ci{0.707}{.017} & \ci{0.833}{.017} & \ci{0.892}{.009} \\
ST-Adapter & \xmark & \xmark & \ci{0.721}{.016} & \ci{0.852}{.015} & \ci{0.901}{.010} \\
ST-Adapter & \cmark & \xmark & \ci{0.750}{.015} & \ci{0.859}{.015} & \ci{0.901}{.008} \\
ST-Adapter & \cmark & \cmark & \ci{0.753}{.016} & \ci{0.860}{.015} & \ci{0.904}{.009} \\
\midrule
\multicolumn{6}{l}{\textit{MRISegmenter abdominal MRI, frozen DINOv3 ViT-B/16 backbone, DSC}} \\
Adapter & Multi-scale & Proto & 5-shot & 20-shot & full \\
\midrule
LoRA & \xmark & \xmark & \ci{0.883}{.009} & \ci{0.938}{.010} & \ci{0.959}{.005} \\
LoRA & \cmark & \xmark & \ci{0.876}{.010} & \ci{0.940}{.009} & \ci{0.958}{.006} \\
LoRA & \cmark & \cmark & \ci{0.891}{.009} & \ci{0.939}{.010} & \ci{0.960}{.006} \\
ST-Adapter & \xmark & \xmark & \ci{0.898}{.008} & \ci{0.946}{.008} & \ci{0.962}{.006} \\
ST-Adapter & \cmark & \xmark & \ci{0.895}{.008} & \ci{0.948}{.008} & \ci{0.963}{.005} \\
ST-Adapter & \cmark & \cmark & \ci{0.912}{.007} & \ci{0.951}{.008} & \ci{0.964}{.005} \\
\bottomrule
\end{tabular}%
}
\label{tab:ablation-adapter-dino}
\end{table}

%% file: tables/efficiency.tex
\begin{table}[p]
\centering
\caption{\textbf{Computational efficiency.} All methods are evaluated under the same setting using a single A100 40GB GPU, an nnUNet 3D full resolution patch of $64\times192\times160$, batch size $1$, and a single forward pass. We report total and trainable parameters, GFLOPs per patch, peak memory, and median latency over $30$ runs. SNIP uses only 5M trainable parameters, while the higher FLOPs and latency mainly come from processing the frozen ViT-B backbone at its native $384\times384$ resolution.}
\setlength{\tabcolsep}{3.5pt}
\resizebox{\columnwidth}{!}{%
\begin{tabular}{lrrrrr}
\toprule
Method & \makecell{Params\\(M)} & \makecell{Train.\\(M)} & \makecell{GFLOPs} & \makecell{Mem\\(GB)} & \makecell{Lat.\\(ms)} \\
\midrule
MedNeXt-M            & 17.5 & 17.5 &   464 & 1.83 &  97.3 \\
nnU-Net              & 31.1 & 31.1 & 1057  & 1.28 &  37.5 \\
STU-Net-B            & 58.2 & 58.2 & 1415  & 1.97 &  50.2 \\
\midrule
SNIP (DINOv3)     & 90.7 & \textbf{5.0} & 2824  & 1.96 &  73.8 \\
SNIP (V-JEPA)     & 91.8 & \textbf{5.0} & 16419 & 3.16 & 198.9 \\
\bottomrule
\end{tabular}%
}
\label{tab:efficiency}
\end{table}

%% file: tables/sweep-brain.tex
\begin{table}[t]
\centering
\caption{\textbf{Performance comparison between SNIP and nnSSL on MSD Hippocampus across data splits.} SNIP achieves comparable or slightly better performance than nnSSL, which is pretrained on large scale brain MRI data, across different data regimes. Results are reported with 95\% confidence intervals.}
\setlength{\tabcolsep}{3pt}
\resizebox{\columnwidth}{!}{%
\begin{tabular}{lccccc}
\toprule
Method & \makecell{Train.\\Param.} & 10-shot & 20-shot & 30-shot & full \\
\midrule
nnSSL & 102.4\,M & \ci{0.857}{.010} & \ci{0.869}{.010} & \ci{0.872}{.010} & \ci{\textbf{0.885}}{.009} \\
SNIP (V-JEPA) & 5.0\,M & \ci{\textbf{0.865}}{.009} & \ci{\textbf{0.877}}{.010} & \ci{\textbf{0.880}}{.010} & \ci{\textbf{0.885}}{.011} \\
\bottomrule
\end{tabular}
}
\label{tab:sweep-brain}
\end{table}